\documentclass{article}
\usepackage{iclr2027_conference,times}
\usepackage[T1]{fontenc}
\usepackage{amsmath,amssymb,amsthm,mathtools}
\usepackage{booktabs,array}
\usepackage{graphicx,tikz}
\usetikzlibrary{matrix}
\usepackage{enumitem}
\usepackage{microtype,placeins,xurl,xcolor,hyperref}
\usepackage{caption,etoc,wrapfig}
\usepackage{fontawesome5}
\usepackage[capitalise,noabbrev,nameinlink]{cleveref}
\newcommand{\CThreeTableStyle}{\fontsize{8}{9.5}\selectfont\setlength{\tabcolsep}{3pt}\renewcommand{\arraystretch}{0.95}}
\makeatletter
\renewcommand{\paragraph}{\@startsection{paragraph}{4}{\z@}{0pt}{-\fontdimen2\font}{\normalfont\normalsize\bfseries}}
\makeatother
\definecolor{CThreeLinkRose}{HTML}{8B526B}
\definecolor{CThreeCiteLilac}{HTML}{716096}
\definecolor{CThreeUrlTeal}{HTML}{2F777B}
\hypersetup{colorlinks=true,linkcolor=CThreeLinkRose,citecolor=CThreeCiteLilac,urlcolor=CThreeUrlTeal,
  pdftitle={Cache Complete Cone Prefill for Local-Attention Decoders},
  pdfauthor={Zhaoyun Chen, Kehan Liu, Li Ao, Yiyang Liu, Xianquan Yan}}
\crefname{appendix}{Appendix}{Appendices}
\Crefname{appendix}{Appendix}{Appendices}
\newtheorem{theorem}{Theorem}
\newtheorem{definition}{Definition}
\newtheorem{lemma}{Lemma}
\newtheorem{proposition}{Proposition}
\newtheorem{corollary}{Corollary}
\newcommand{\method}{\textsc{C3P}}
\newcommand{\cone}{\operatorname{Cone}}
\newcommand{\anc}{\operatorname{Anc}}
\newcommand{\pred}{\operatorname{Pred}}
\newcommand{\dkv}{d_{\mathrm{kv}}}
\newcommand{\dff}{d_{\mathrm{ff}}}
\newcommand{\nvoc}{n_{\mathrm{voc}}}
\newcommand{\Npair}{N_{\mathrm{pair}}}
\newcommand{\Lslice}{L_{\mathrm{slice}}}
\newcommand{\repo}{Lucca-Chen/cache-complete-cone-prefill}
\newcommand{\linktt}{\fontencoding{T1}\fontfamily{ntxtt}\selectfont}
\newcommand{\repolink}{\href{https://github.com/\repo}{\linktt github.com/\repo}}
\newcommand{\codelink}{{\centering\small\vspace{-1.6ex}\faGithub\hspace{0.4em}\textbf{Code}\hspace{0.6em}\repolink\par}}
\title{Cache Complete Cone Prefill\\for Local-Attention Decoders}
\author{Zhaoyun Chen\thanks{Equal contribution.} \quad Kehan Liu\footnotemark[1] \quad Li Ao \quad Yiyang Liu \quad Xianquan Yan\thanks{Corresponding author: \texttt{yanx@u.nus.edu}.} \\
National University of Singapore}
\iclrfinalcopy
\begin{document}
\etocdepthtag.toc{main}
\raggedbottom
\maketitle

\begin{abstract}
Prefill processes a prompt before generation begins and contributes directly to the time to first token. In decoders with local attention, part of this work affects neither the next token nor any later one. We propose \emph{Cache Complete Cone Prefill} (\method{}), a training- and calibration-free accelerator for local-attention decoders that retains pretrained weights and the native decoding interface. \method{} traces dependencies backward from the requested logits and the cached state read by later decoding, then executes only the resulting \textit{cone}. We prove that it reproduces both exactly in real arithmetic and is minimal among schedules that only delete original operations. We derive closed-form expressions for how many token positions each layer must process, explaining how prompt length, attention window size, and model depth determine the available savings. On an A100, \method{} reduces BF16 Mistral-7B prefill latency by up to $10.6\%$ over a FlashAttention-2 baseline that already uses final-layer slicing, and the gain holds inside the vLLM serving engine. It carries over to current hybrid models, including mixture-of-experts models, where it grows with prompt length. We further ask whether an exact method could keep less by storing the cached state in another form, and establish conditions under which the information in the cone's inputs cannot be discarded. In sum, \method{} combines training-free, plug-and-play prefill acceleration with rigorous guarantees on exactness and computational minimality.
\end{abstract}
\codelink

\section{Introduction}
\vspace{-3pt}
\label{sec:introduction}

Before generating its first token, a decoder normally passes every prompt position through every layer. This \emph{dense prefill} produces the requested prompt logits and the cached information read by subsequent decoding, which we call the \emph{continuation state}. For next-token generation, only the last prompt position needs logits. This raises a practical question: how much prefill work can an existing model skip while preserving both results, without retraining or changing its decoding interface?

Local attention offers a structural opportunity. Each output depends on a recent window, so even after several layers its dependencies may cover only a suffix of a long prompt. Mistral-7B uses sliding-window attention throughout its stack \citep{jiang2023mistral}; other models mix local and global layers \citep{gemmateam2025gemma3,openai2025gptoss,amini2025lfm2}. Computing every position at every layer can therefore do work that neither the requested logits nor future decoding will use.

A simple shortcut computes the final layer's attention output and feed-forward block only at the last position. We call this \emph{final-layer slicing} (FLS). Extending it to earlier layers requires more care: the last query still needs keys and values from its window, those projections require lower-layer outputs, and later decoding needs its own cached values. These dependencies must be planned together across layers.

\begin{figure}[t]
\centering
\includegraphics[width=0.85\textwidth]{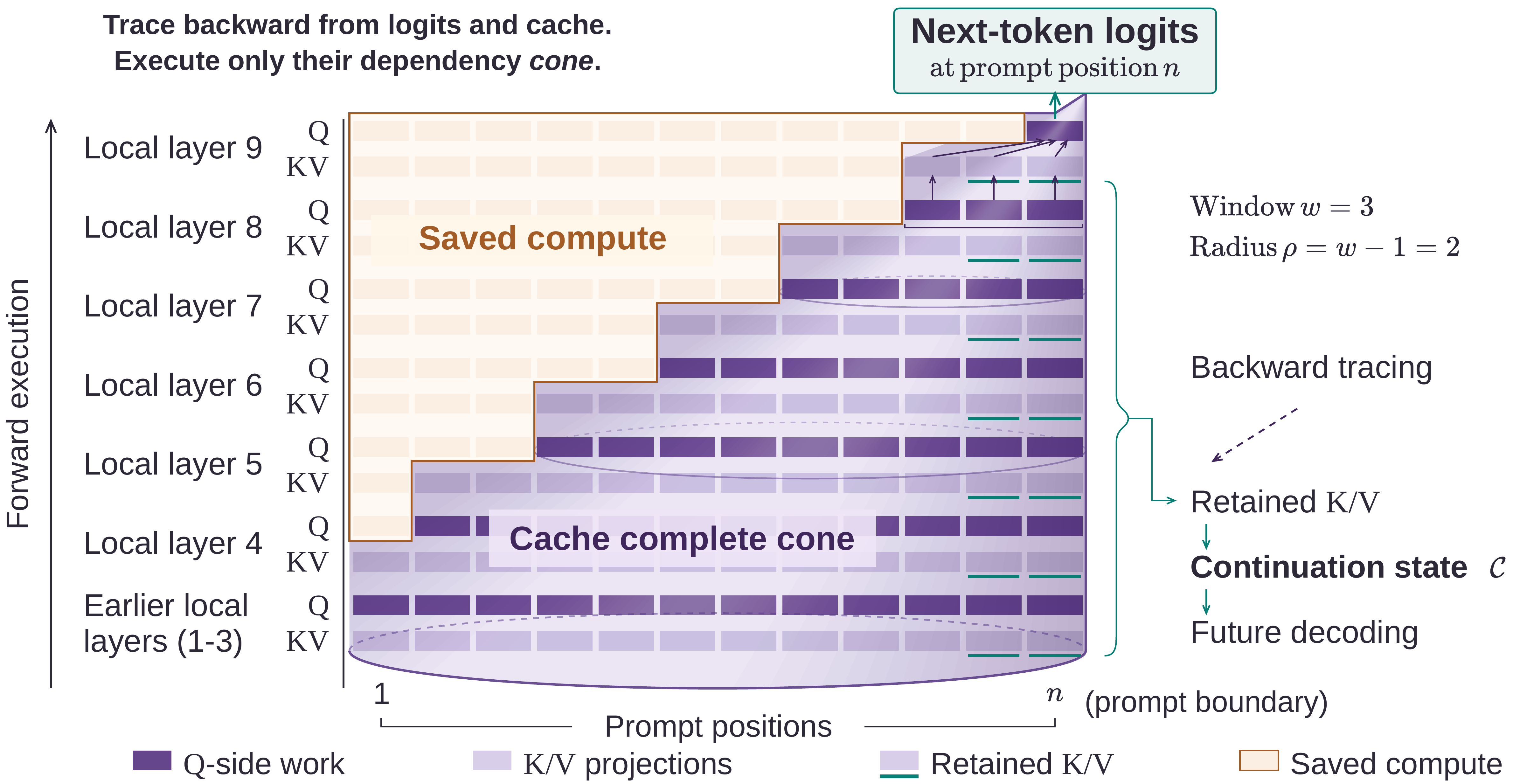}
\caption{\textbf{Trace backward from both logits and the state needed for decoding.} A 12-token prompt, nine layers, and a three-token window ($n=12$, $L=9$, $w=3$). Purple Q bands require full outputs, including queries, attention outputs, and feed-forward work; purple KV bands require key/value projections. Orange work is skipped, and teal entries form the continuation state. The top layer needs one full-output row and three K/V rows. Their dependencies expand the suffix by two positions per layer toward the input.}
\label{fig:concept}
\end{figure}

We propose \emph{Cache Complete Cone Prefill} (\method{}) to perform this planning. Starting from the logits and continuation state, it follows dependencies backward and evaluates only the resulting \emph{cache-complete cone} (\cref{fig:concept}). \textbf{\method{} needs no training or calibration}: it uses the original weights and plugs into generation by returning the native state consumed by decoding. We prove preservation of the logits and state in real arithmetic, and minimality among schedules that only delete original operations. With FlashAttention-2, it saves 55--269\,ms per Mistral-7B prefill beyond FLS on an A100 at 16,384 and 32,512 tokens.

The native cache representation need not itself be the smallest sufficient representation. For example, if future attention gives several values identical weights, their combined effect can be represented by a sum. We therefore also ask what information an exact implementation must retain when it may change the encoding. We answer this question for a fixed-key attention layer and for multilayer local decoders satisfying explicit observability conditions, connecting the execution cone to an information lower bound.

Our contributions are:
\begin{itemize}[leftmargin=*,itemsep=2pt,topsep=2pt]
\item \textbf{Training-free, plug-and-play prefill acceleration.} We introduce \method{}, retaining pretrained weights and the native decoding interface while removing unnecessary computation. We prove exact preservation of the requested logits and continuation state in real arithmetic (\cref{sec:method}).
\item \textbf{Practical gains beyond optimized baselines.} We demonstrate $1.045$--$1.119\times$ BF16 Mistral-7B speedups over FLS with FlashAttention-2, saving 55--269\,ms per request. Synthetic FP32 local decoders achieve up to $10.65\times$ speedup and $80.30\%$ lower peak allocated memory over FLS (\cref{sec:experiments}). Current hybrid models, including two mixture-of-experts (MoE) models and prompts of up to 256K tokens, gain $1.055$--$1.143\times$ over FLS, and the gain holds inside a serving engine and under batching, tensor parallelism, and pipeline parallelism.
\item \textbf{Minimal computation and predictable work savings.} We prove that the cone is the unique inclusion-minimal choice among deletion-only schedules and derive closed-form full-output and K/V row counts for local attention (\crefrange{sec:method}{sec:geometry}).
\item \textbf{Information limits beyond the native cache.} We derive minimum continuous sufficient value-state dimensions for fixed-key attention. For purely local multilayer decoders satisfying explicit observability conditions, we prove that the prompt logits and sufficiently long legal continuations identify the cone's input rows, constraining even re-encoded states (\cref{sec:behavior}, \cref{app:behavior}).
\end{itemize}

\section{Cache Complete Cone Prefill}
\vspace{-3pt}
\label{sec:method}

If every layer attends only to the last $w$ positions, the top layer needs inputs only from about position $n-w$ onward, the layer below it from about $n-2w$, and so on, so the positions that matter form a suffix that widens toward the input. \method{} computes exactly these suffixes, together with the state that later decoding reads. The same rule covers key/value rows, convolution buffers, and global layers through one backward closure (\cref{eq:cone}) and one row recurrence (\cref{eq:recurrence}). To skip work without changing the model's results, we first identify what prefill must produce. We then retain each computation needed to produce those values, working backward through the model. \cref{app:proofs} gives the formal assumptions and all proofs.

\subsection{Outputs and Continuation State}
\label{sec:contract}

For a length-$n$ prompt, the requested outputs are usually the logits at its last position $n$. The continuation state consists of the values and metadata that later decoding may read: cached keys and values, convolution buffers where applicable, and their positions. A \emph{legal continuation} appends tokens within the declared context length.

Represent dense prefill by a static computation graph $G=(\mathcal V,\mathcal E)$. Its nodes are computed values, such as hidden rows, projections, attention outputs, and cache entries. An edge $u\to v$ means that the operator producing $v$ can read $u$ under its mask or receptive field. The architecture, prompt length, and requested interface determine this graph before any activations are evaluated. Let $\mathcal O$ and $\mathcal C$ be the nodes for the requested outputs and continuation state. Their union $\Omega=\mathcal O\cup\mathcal C$ gives the \emph{targets} of the computation. The schedule derived from this graph is therefore static: it depends on the configuration and the prompt length.

\subsection{Backward Closure}
\label{sec:cone}

If a value is needed, so are the inputs of its original operator. Repeating this rule backward retains all ancestors of the targets:
\begin{equation}
\cone(\Omega)=\Omega\cup\anc_G(\Omega).
\label{eq:cone}
\end{equation}
We call this set the \emph{cache-complete cone}. It is cache-complete because it includes the state needed by later decoding, as well as the requested logits. Its cone shape in a local decoder comes from dependencies widening toward the input. \method{} evaluates its nodes with the original operators, installs the native continuation state, and skips the remaining nodes.

\subsection{Exactness and Minimality}
\label{sec:guarantee}

Every input of a retained operation is itself retained, so each retained operation receives the same values as in dense prefill. This gives two guarantees, with full statements and proofs in \cref{app:proofs}.
\begin{theorem}[Equality in real arithmetic]
\label{thm:exact}
In real arithmetic, evaluating $\cone(\Omega)$ with the original operators and skipping every other node reproduces dense prefill on the requested outputs $\mathcal O$ and the continuation state $\mathcal C$, so every legal continuation produces the same outputs.
\end{theorem}

Induction in graph order establishes equal retained values. Decoding then starts from equal states and receives the same tokens, so induction over decoding steps establishes equal future outputs (\cref{app:proofs}).\footnote{Floating-point execution introduces rounding error; deriving bounds on the resulting deviations is left to future work in numerical analysis of neural-network inference.}

Could a schedule delete more while still using the same operators and state representation? A \emph{deletion-only} schedule evaluates a subset of the original operations, each with its original inputs, while keeping the operators and state encoding unchanged.
\begin{theorem}[Minimality among deletion-only schedules]
\label{thm:minimal}
Every deletion-only schedule that produces $\Omega$ and is selected from the static graph and interface alone must retain $\cone(\Omega)$, which is therefore the unique inclusion-minimal choice.
\end{theorem}
Deleting an ancestor would leave a retained operator without an original input. Thus \textbf{no deletion-only schedule planned from the static graph can skip more work than \method{}}.

\subsection{Full-Output and K/V Rows}
\label{sec:rows}

To turn the graph into a schedule, group values by layer and position. A \emph{row} is a hidden vector at one position; layer $\ell$ maps layer-$(\ell-1)$ rows to layer-$\ell$ rows, for $\ell=1,\ldots,L$. Attention combines positions, whereas normalization, projections, residual addition, and the feed-forward block act separately at each position. Let $\mathcal A_\ell(i)$ contain the input positions read by attention for output $i$, and let $\mathcal B_\ell$ contain those needed to build the layer's continuation state. Other operators follow the same rule with their own input supports (\cref{app:operators}).

Let $\mathcal R_\ell$ be the positions requiring full layer outputs, starting from $\mathcal R_L=\{n\}$. Such rows need their queries, attention outputs, output projections, and feed-forward computation, collectively called \emph{Q-side work} and labeled Q in \cref{fig:concept}. Keys and values are needed both for these outputs and for the future cache. Their positions form $\mathcal P_\ell$, giving
\begin{equation}
\mathcal P_\ell=\mathcal B_\ell\cup\bigcup_{i\in\mathcal R_\ell}\mathcal A_\ell(i),
\qquad
\mathcal R_{\ell-1}=\mathcal R_\ell\cup\mathcal P_\ell.
\label{eq:recurrence}
\end{equation}
The second union also retains each output's own input for its residual path. Positions in $\mathcal P_\ell\setminus\mathcal R_\ell$ need only K/V production, with no full output. This recurrence gives exactly the cone's required rows (\cref{lem:recurrence}). Planning runs backward and execution forward, as summarized in \cref{tab:schedule}. The graph serves the analysis and is never built at run time: planning only evaluates this recurrence, once per prompt.

For example, in \cref{fig:concept}, only position 12 needs a full output from layer 9. Its three-token window reads keys and values at positions 10--12; the cache for the next query keeps positions 11--12, which are already among them. Layer 8 therefore needs full outputs at these three positions, whose windows in turn read K/V at positions 8--12. In layer 9, positions 10 and 11 supply K/V without running their own attention outputs or feed-forward blocks. The same positions require full outputs one layer below: a row's role is determined separately at each layer. Continuing backward, layer 4 needs 11 full-output rows but K/V at all 12 positions, and layers 1--3 run in full. The full-output rows and the K/V rows thus form two suffixes, each widening by two positions per layer until it covers the prompt.

\begin{table}[t]
\centering
\caption{\textbf{Plan backward, execute forward.} Each attention operation uses the original parameters, absolute positions, masks, head mapping, and cache conventions.}
\label{tab:schedule}
\CThreeTableStyle
\begin{tabular}{@{}>{\raggedright\arraybackslash}p{.17\linewidth}>{\raggedright\arraybackslash}p{.77\linewidth}@{}}
\toprule
Stage & Operation \\
\midrule
Initialize & Set $\mathcal R_L=\{n\}$; read attention supports $\mathcal A_\ell(\cdot)$ and state supports $\mathcal B_\ell$. \\
Plan backward & For $\ell=L,\ldots,1$, form $\mathcal P_\ell$ and $\mathcal R_{\ell-1}$ by \cref{eq:recurrence}. \\
Execute forward & For $\ell=1,\ldots,L$, normalize and project K/V on $\mathcal P_\ell$, and compute full outputs on $\mathcal R_\ell$. \\
Install and read out & Store the continuation state with its metadata; apply the final normalization and output head to the requested row. \\
\bottomrule
\end{tabular}
\end{table}

\section{Local-Attention Geometry}
\vspace{-3pt}
\label{sec:geometry}

The recurrence identifies which rows to compute. For sliding-window attention these rows form prompt suffixes, so their lengths describe how much work remains. We derive these lengths and then examine how global layers change them.

\subsection{Suffix Lengths}
\label{sec:suffix}

A causal window of size $w_\ell$ includes the current position and $\rho_\ell=w_\ell-1$ earlier positions. Thus
\begin{equation}
\mathcal A_\ell(i)=\{\max(1,i-\rho_\ell),\ldots,i\}.
\label{eq:local-support}
\end{equation}
The first decoding query, at position $n+1$, reads the last $\rho_\ell$ prompt positions, so a minimal rolling cache retains $b_\ell=\min(n,\rho_\ell)$ of them \citep{jiang2023mistral}. More generally, allow a state buffer of $b_\ell$ positions. If the required full outputs form a suffix of length $q_\ell=|\mathcal R_\ell|$, the attention window expands it backward and the buffer can extend it further:
\begin{equation}
q_{\ell-1}=\min\{n,\max(q_\ell+\rho_\ell,b_\ell)\},
\qquad q_L=1.
\label{eq:buffer}
\end{equation}
Both the attention inputs and the cached positions are suffixes ending at $n$. Their union therefore takes the larger length, explaining the maximum in \cref{eq:buffer}; the outer minimum clips it at the prompt start. The K/V rows form this same suffix, with $p_\ell=|\mathcal P_\ell|=q_{\ell-1}$. When $b_\ell\leq q_\ell+\rho_\ell$ at every layer, as for the minimal rolling cache, the buffer adds no further dependencies. Hence
\begin{equation}
q_\ell=\min\Bigl\{n,\,1+\sum_{\ell'=\ell+1}^{L}\rho_{\ell'}\Bigr\}.
\label{eq:suffix}
\end{equation}
For uniform radius $\rho$, the full-output and K/V counts reduce to
\begin{equation}
q_\ell=\min\{n,1+(L-\ell)\rho\},
\qquad p_\ell=\min\{n,q_\ell+\rho\}.
\label{eq:counts}
\end{equation}
K/V production extends $\rho$ positions beyond full-output work until the suffix reaches the prompt start, explaining the two bands in \cref{fig:concept}. In that example ($n=12$, $L=9$, $\rho=2$), $q_\ell$ is 1, 3, 5, 7, 9, and 11 in the six top layers and 12 below. \method{} therefore computes 72 of the 108 full-output rows of dense prefill and 83 of its 108 K/V rows, whereas FLS computes 97 and 99.

\subsection{Work and Memory Savings}
\label{sec:sliced}
\label{sec:work}

Call a layer \emph{sliced} when it needs fewer than $n$ full outputs. For $n>1$ and $\rho>0$, the number of such layers is
\begin{equation}
\Lslice=\min\Bigl\{L,\Bigl\lceil\frac{n-1}{\rho}\Bigr\rceil\Bigr\}.
\label{eq:sliced}
\end{equation}
In words, the suffix widens by $\rho$ positions per layer and covers the prompt after about $n/\rho$ layers, so only that many layers are sliced, or all $L$ in a shallower model. FLS slices only the last layer. Narrow windows let \method{} slice many more; once the cone reaches the prompt start, additional lower layers are dense in both schedules and dilute the relative saving.

These row counts also determine the retained matrix computation. For blocks whose total query width equals the hidden width $d$, let $\dkv$ be the total key or value width and $\dff$ the gated feed-forward width, as in our synthetic models and Mistral-7B. For a uniform window $w$, the last $q$ queries read
\begin{equation}
\Npair(q)=\sum_{i=n-q+1}^{n}\min(w,i)
\label{eq:pairs}
\end{equation}
query-key pairs. The layer's multiply-accumulate (MAC) count is
\begin{equation}
M_\ell=q_\ell(2d^2+3d\dff)+2p_\ell d\dkv+2d\Npair(q_\ell).
\label{eq:mac}
\end{equation}
The terms count full-output projections and feed-forward work, K/V projections, and the two attention contractions. The total $M$ sums these terms and the common output-head cost $d\nvoc$, where $\nvoc$ is the vocabulary size. FLS has $q_\ell=p_\ell=n$ below the last layer, $q_L=1$, and $p_L=\min(n,w)$. This count covers matrix products; measured latency also includes elementwise operations, memory traffic, and kernel overheads. \cref{app:analytic-grid} evaluates the formula on 1,344 configurations.

\textbf{Worked example.} Mistral-7B has $L=32$ layers with windows of $w=4{,}096$ tokens, so $\rho=4{,}095$. For a prompt of $n=16{,}384$ tokens, \cref{eq:counts} gives the complete plan:
\begin{center}
\CThreeTableStyle\setlength{\tabcolsep}{6pt}%
\begin{tabular}{@{}lrrrrrr@{}}
\toprule
Layer $\ell$ & 32 & 31 & 30 & 29 & 28 & 1--27 \\
\midrule
Full-output rows $q_\ell$ & 1 & 4,096 & 8,191 & 12,286 & 16,381 & 16,384 \\
K/V rows $p_\ell$ & 4,096 & 8,191 & 12,286 & 16,381 & 16,384 & 16,384 \\
\bottomrule
\end{tabular}
\end{center}
Five layers are sliced, as \cref{eq:sliced} gives, against one for FLS. These numbers are the entire schedule: planning is $L$ steps of integer arithmetic, done once per prompt. By \cref{eq:mac}, the plan needs 4.67\% fewer MACs than FLS, and the measured latency is 4.3\% lower. At 32,512 tokens the same recurrence slices eight layers, and the latency is 10.6\% lower (\cref{sec:mistral}).

\textbf{The savings come from computation and intermediate tensors.} With uniform minimal rolling caches of length $b=\min(n,\rho)$, all schedules retain the same parameters and $2Lb\dkv$ cache entries. \method{} can reduce the peak memory used to produce them while keeping the native cache layout. Queries, attention outputs, and feed-forward activations are produced only for full-output rows, and K/V projections only for K/V rows. Their intermediate tensors therefore shrink with $q_\ell$ and $p_\ell$.

\subsection{Global Layers}
\label{sec:global}

A global attention layer reads and caches K/V from all prompt positions. Every layer below it must therefore produce all positions, although the global layer itself can still restrict its full-output rows. Only that layer and the layers above it can be sliced. This explains why local/global mixtures can offer a smaller opportunity than fully local stacks (\cref{app:operators}). Slicing then starts at the top and stops at the last global layer. In Gemma-3-4B, four 1,024-token local layers follow that layer, so from the top down the full-output suffix has 1, 1,024, 2,047, and 3,070 rows in them and 4,093 rows in the global layer itself: at 131,072 tokens, the global layer computes full outputs on 3\% of the prompt while still projecting keys and values at every position. In LFM2-2.6B, two width-three convolutions follow the last global layer, and the three sliced layers compute full outputs on only 1, 3, and 5 rows. Because the global layer attends over the whole prompt, the attention that it skips grows quadratically with $n$, so the gain of a hybrid model grows with context (\cref{sec:other}). If the top layer is global, nothing can be sliced beyond FLS, and \method{} computes the same rows as FLS after a plan that takes microseconds (\cref{app:further-planner}). We next test whether these structural predictions translate into measured gains, including with optimized attention kernels.

\section{Experiments}
\vspace{-3pt}
\label{sec:experiments}

We evaluate three consequences of the schedule: how window size and depth affect performance, whether gains persist with FlashAttention-2, and how global layers constrain the gains in mixed architectures. We then test whether the gains hold in serving configurations.

\subsection{Setup and Schedule Validation}
\label{sec:setup}
\label{sec:numerics}

Dense, FLS, and \method{} use the same weights, masks, positions, and continuation-state layout. FLS isolates the saving beyond the final-layer shortcut. The synthetic experiments share a tiled PyTorch scaled dot-product attention (SDPA) executor and use 8,192-token prompts at batch size one on an A100-SXM4-40GB. Depths $L\in\{4,8,16,32,64\}$ and windows $w\in\{32,128,512,2048,8192\}$ give 25 configurations, each with three independent initializations. FP32 runs disable TF32. Timings cover planning through readout, including cache installation; speedups are geometric means of paired FLS/\method{} latency ratios over 20 repetitions and the three initializations (\cref{app:protocol}).

\paragraph{Correctness checks.} The planned rows are identical to those found by explicit graph reachability in all 1,764 configurations that we check. Execution matches dense prefill up to rounding. Against an independent dense CPU implementation in FP64, the largest error on eight small configurations is below $9\times10^{-16}$. On all 75 FP32 cases, FLS and \method{} both match dense outputs and caches within an absolute tolerance of $2\times10^{-5}$ and a relative tolerance of $2\times10^{-4}$, at prefill and at eight fixed continuation inputs (\cref{app:synthetic}).

\paragraph{Planning cost.} Planning is one backward pass over the layers. For $L=32$ it takes 16.2--16.8\,$\mu$s at any prompt length from 128 to 1,048,576 tokens, and every timing in this paper includes it (\cref{app:further-planner}).

\paragraph{Numerics in BF16.} \method{} stays within the variation among ordinary dense executions. On four hybrid models, its largest logit deviation from dense prefill is no larger than that of two ordinary variants of dense prefill, one with 2,048-token chunks and one with a different attention kernel, in all 40 runs. On Mistral-7B with natural text, 256-token greedy generations are identical to those of dense prefill in 100 of 100 cases, and the mean negative log-likelihood differs by at most $7.1\times10^{-6}$ nats per token. Over 120 needle-retrieval prompts at up to 128K tokens, \method{} answers exactly the same prompts correctly as dense prefill (\cref{app:further-numerics}).

\subsection{Synthetic Grid}
\label{sec:grid}

\begin{figure}[t]
\centering
\includegraphics[width=\linewidth]{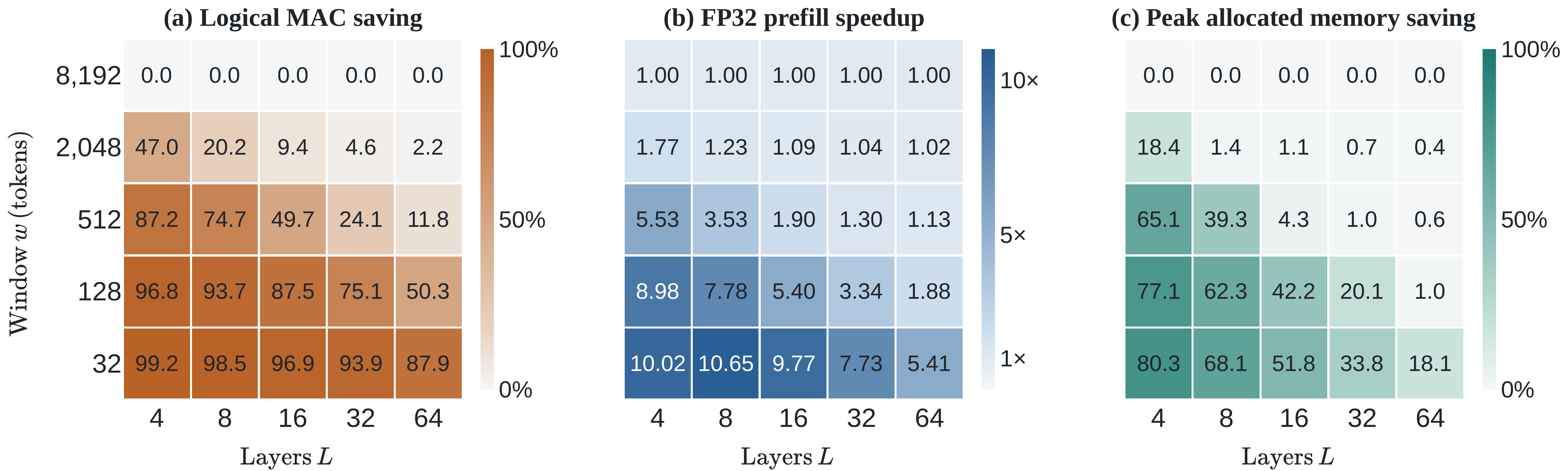}
\caption{\textbf{The geometry predicts which configurations benefit.} All 25 depth and window configurations with 8K-token prompts, relative to FLS. (a) Logical MAC saving from \cref{eq:mac}. (b) A100 FP32 prefill speedup over three initializations and 20 paired repetitions each. (c) Peak allocated memory reduction, using each schedule's maximum across initializations. Parameters and cache layouts are identical across schedules.}
\label{fig:grid}
\end{figure}

\cref{fig:grid} follows the geometric prediction: narrow windows leave a smaller cone, while a full-prompt window removes no additional MACs. For every window shorter than the prompt, \method{} is faster than FLS, by $1.021$--$10.647\times$. The maximum occurs at $L=8$, $w=32$; peak allocated memory falls by up to $80.30\%$ at $L=4$, $w=32$. At $L=32$, $w=128$, logical MACs fall by $75.12\%$, prefill runs $3.34\times$ faster, and peak allocated memory falls by $20.12\%$.

At $w=2048$, the measured speedups are within $6.3\%$ below the MAC ratios; for $L=4$, the speedup is $1.769\times$ against a MAC ratio of $1.887\times$. Thus the counts explain the performance pattern while actual latency also reflects execution overhead.

\subsection{Mistral-7B with FlashAttention-2}
\label{sec:mistral}

\begin{figure}[t]
\centering
\includegraphics[width=\linewidth]{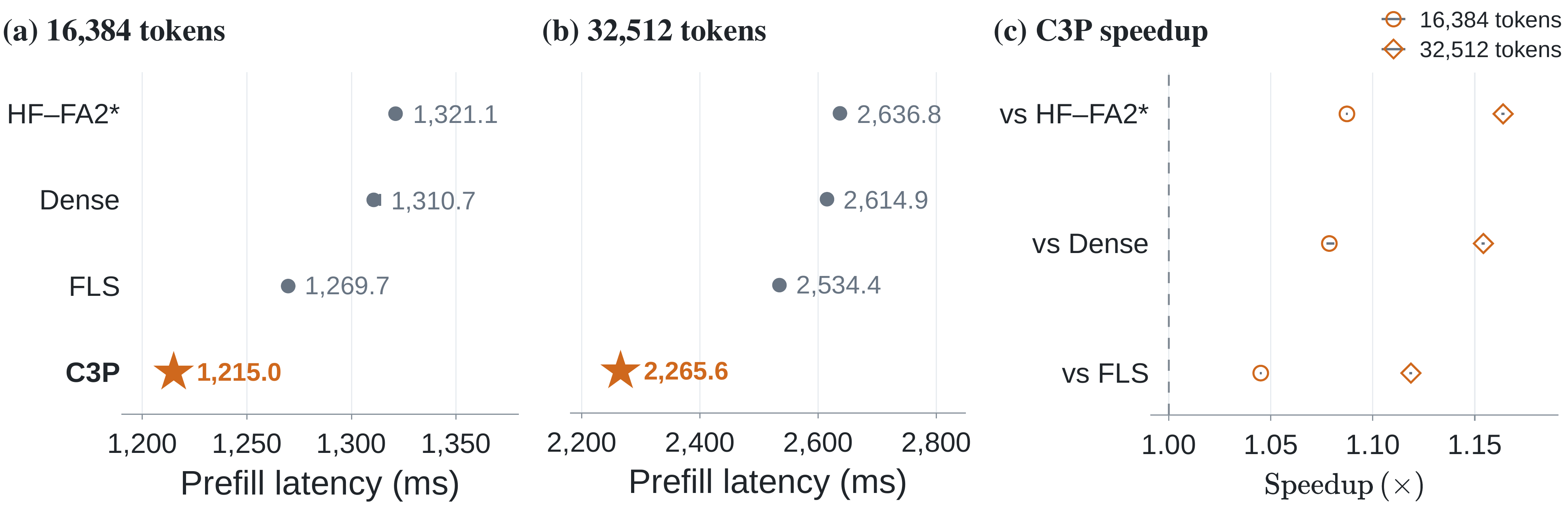}
\caption{\textbf{C3P gains persist with FA2.} BF16 Mistral-7B on an A100 40GB. (a,b) Mean prefill latency at the indicated prompt lengths, with separate horizontal scales; stars mark C3P. (c) Paired geometric speedups over each comparator; circles denote 16,384 tokens and diamonds 32,512. Error bars are 95\% within-text paired bootstrap intervals over three texts and 20 paired repetitions; those in (c) are very short. FLS is final-layer slicing; HF--FA2* aligns the window convention with the shared FA2 executor (\cref{app:fa2-protocol}).}
\label{fig:mistral}
\end{figure}

Does removing rows still help when attention itself is optimized? We run BF16 Mistral-7B with FlashAttention-2 (FA2) \citep{dao2024flashattention2} on an A100 40GB at batch size one, using three fixed text fragments at lengths 16,384 and 32,512. Dense, FLS, and \method{} share the FA2 executor; HF--FA2* is a Hugging Face comparator with matching window endpoints. Every method returns the last-position logits and installs the cache. Timings include alignment, padding, and cache installation (\cref{app:fa2-protocol}).

FLS is the fastest measured comparator at both lengths. \method{} improves on it by $1.0451\times$ and $1.1187\times$, saving 54.75 and 268.88\,ms per prefill (\cref{fig:mistral}). Every text--length pair has a 95\% paired interval above one. Speedups over HF--FA2* are $1.0873\times$ and $1.1639\times$. \textbf{Cross-layer row selection remains useful after optimizing the attention kernel.}

The growth with prompt length follows the local geometry. Mistral has 32 layers and a 4,096-token window, so \cref{eq:sliced} gives five sliced layers at 16,384 tokens and eight at 32,512, compared with one for FLS. Its wide windows make the cone reach the prompt start within a few layers, leaving most of the stack dense. A longer prompt lets the narrow upper-layer suffix persist for more layers. This explains both the smaller gains than on narrow-window synthetic models and the larger gains at the longer prompt.

\cref{app:fa2-results} provides per-text results, and \cref{app:mistral-sdpa} reports the separate SDPA comparison.

\subsection{Mixed Architectures}
\label{sec:other}

The global-layer rule predicts where hybrid models can benefit. \method{} slices five of Gemma-3-4B's 34 layers and three of LFM2-2.6B's 30, starting at each model's last global layer (\cref{app:models}). This yields $1.115$--$1.152\times$ speedups over native Hugging Face SDPA on Gemma and $1.067$--$1.081\times$ over FLS on LFM2. \cref{tab:performance} summarizes these and the additional precision/backend results; \cref{app:results,app:further-models} give every configuration.

The same rule applies to current hybrid models (\cref{app:further-models}) with long contexts and MoE feed-forward blocks \citep{shazeer2017outrageously,fedus2022switch,liu2027deadexperts}. Over FLS, \method{} reaches $1.136\times$ on LFM2.5-8B-A1B, a 32-expert MoE, at 124K tokens, $1.124\times$ on LFM3-1.7B at 256K, $1.093\times$ on Laguna-XS.2, a 33B-parameter MoE with 256 experts, at 256K, and $1.143\times$ on Gemma-3-4B at 128K. The gain grows with prompt length in every model, because \method{} also restricts the last global layer to the rows read above it, and the attention work skipped there grows quadratically. At 256K tokens this saves 6.3\,s per prompt on Laguna-XS.2. In the two MoE models, expert routing is per token, so skipped rows never reach the router: on LFM2.5-8B-A1B, expert time in the three sliced layers falls from 11.9--134.6\,ms under FLS at 8K--124K tokens to 1.9--2.3\,ms. \cref{app:further-prediction} compares these gains with the closed-form prediction.

\begin{table}[t]
\centering
\caption{\textbf{Prefill gains across workloads.} A100 GPUs; K denotes 1,024 tokens, and 256K denotes 262,000. Synthetic ranges cover the 20 configurations with windows shorter than the prompt. Gemma and LFM2 use their protocols' median aggregates. The last four rows report geometric means over books (\cref{app:further-models}).}
\label{tab:performance}
\CThreeTableStyle
\begin{tabular}{@{}llll@{}}
\toprule
Workload / precision & Prompt length & Comparator & Speedup \\
\midrule
Synthetic / FP32 & 8K & FLS & $1.021$--$10.647\times$ \\
Synthetic / BF16 & 8K & FLS & $1.020$--$9.886\times$ \\
Mistral / BF16, FA2 & 16,384 / 32,512 & FLS & $1.0451/1.1187\times$ \\
Mistral / BF16, SDPA & 8,192 / 16,384 / 32,736 & FLS & $1.012/1.045/1.120\times$ \\
Gemma-3-4B / BF16 & 32K / 64K / 128K & Native HF SDPA & $1.115/1.134/1.152\times$ \\
LFM2-2.6B / BF16 & 8K / 16K / 32K & FLS & $1.067/1.073/1.081\times$ \\
Gemma-3-4B / BF16 & 8K / 32K / 128K & FLS & $1.085/1.120/1.143\times$ \\
LFM2.5-8B-A1B / BF16 & 8K / 32K / 124K & FLS & $1.082/1.105/1.136\times$ \\
LFM3-1.7B / BF16 & 32K / 128K / 256K & FLS & $1.055/1.094/1.124\times$ \\
Laguna-XS.2 / BF16 & 8K / 64K / 256K & FLS & $1.061/1.081/1.093\times$ \\
\bottomrule
\end{tabular}
\end{table}

\begin{table}[t]
\centering
\caption{\textbf{The gain holds in serving configurations.} Speedup of \method{} over FLS in the same setting, in BF16 on A100 GPUs. The vLLM rows cover concurrency 1 to 32.}
\label{tab:serving}
\CThreeTableStyle
\begin{tabular}{@{}lll@{}}
\toprule
Setting & Model & \method{} over FLS \\
\midrule
vLLM, continuous batching, 16K-token prompts & Mistral-7B & $1.016$--$1.041\times$ (throughput) \\
vLLM, continuous batching, 32,512-token prompts & Mistral-7B & $1.056$--$1.108\times$ (throughput) \\
Chunked prefill, 2K- and 8K-token chunks & Gemma-3-4B, LFM2.5-8B-A1B & $1.135$--$1.171\times$ \\
Batched prefill, 1--8 prompts per call & LFM2.5-8B-A1B & $1.080$--$1.107\times$ \\
Tensor parallelism, two GPUs & LFM2.5-8B-A1B, LFM2-2.6B & $1.068$--$1.096\times$ \\
Pipeline parallelism, two GPUs, time to first token & LFM2.5-8B-A1B, LFM2-2.6B & $1.069$--$1.105\times$ \\
Pipeline parallelism, two GPUs, throughput & LFM2.5-8B-A1B, LFM2-2.6B & $1.063$--$1.094\times$ \\
Fresh suffix after a cached prefix & LFM2.5-8B-A1B & $1.027$--$1.097\times$ \\
\bottomrule
\end{tabular}
\end{table}

\subsection{Serving Configurations}
\label{sec:serving}

The experiments above prefill one prompt at a time. \cref{tab:serving} tests whether the gain survives the settings of a serving system. Its first two rows run inside vLLM. The other rows test one setting at a time in our own PyTorch executors. \cref{app:further} gives the protocols and full results.

\paragraph{Inside vLLM.} With continuous batching, \method{} raises the throughput of Mistral-7B over FLS by up to 4.1\% at 16K tokens and 10.8\% at 32,512, and lowers the median time to first token by up to 4.3\% and 9.7\%.

\paragraph{Chunks, batches, and cached prefixes.} Under chunked prefill, \method{} plans the cone once for the whole prompt. Above the last global layer, the cone needs only a suffix of the prompt, so \method{} stops every chunk before that suffix at the last global layer, whereas FLS can slice only the last chunk. \method{} therefore keeps the speedup over dense prefill that it has without chunking, and its peak allocated memory is below that of FLS in all 36 chunked cases. The gain also holds when several prompts are prefilled in one call, and for the MoE model it grows with the batch size. After a prefix-cache hit, which removes the shared prefix for every schedule, \method{} still reduces the work on the uncached suffix (last row of \cref{tab:serving}).

\paragraph{Tensor and pipeline parallelism.} The schedule is fixed before execution, and every layer processes contiguous suffixes of positions, so tensors stay rectangular. Tensor parallelism issues the same number of all-reduces, with smaller payloads. A pipeline needs only a static cost-balanced split.

\section{Information a Continuation State Must Keep}
\vspace{-3pt}
\label{sec:behavior}

\method{} hands the decoder its native cache. Could an exact method store less by re-encoding that cache, for example by keeping a sum of values that future attention never distinguishes? \cref{app:behavior} answers this question in two settings, with full statements and proofs. For one attention layer with fixed keys, \cref{thm:behavior-rank} gives the minimum number of real coordinates that a continuous encoding must keep to reproduce $H$ future steps: one step needs only weighted sums of the cached values, and each further step can expose one more value. With uniform attention over three scalar values and an identity readout, sufficient states for horizons one to three are $(v_1+v_2+v_3)$, $(v_1,v_2+v_3)$, and $(v_1,v_2,v_3)$. For purely local stacks whose readout is injective and whose layers are injective in their oldest input, \cref{thm:behavior-stack} and \cref{cor:behavior-boundary} show that the prompt logits and a sufficiently long continuation identify exactly the $q_0=\min(n,1+\sum_\ell\rho_\ell)$ input rows of the cone in \cref{eq:suffix}. Under these conditions, \textbf{the cone also defines an information boundary}: re-encoding may change how this information is stored, but cannot remove it.

\section{Related Work}
\vspace{-3pt}
\label{sec:related}

\method{} connects three questions: which computations are needed, how to execute them efficiently, and what information future decoding can distinguish.

\paragraph{Selecting computation.}
Program slicing retains statements affecting a chosen result \citep{weiser1984program,ferrante1987pdg,horwitz1990interprocedural}, and the backward light cone of a local observable contains all operations in a quantum circuit that can influence its expectation value \citep{li2026practical}. We use both logits and continuation state as targets and derive full-output/K/V schedules and local geometry. LazyLLM, POP, and UniPrefill skip work through importance, calibration, or dynamic sparsity \citep{fu2024lazyllm,he2026pop,fan2026uniprefill}; H2O, SnapKV, StreamingLLM, and Quest alter the retained or accessed context \citep{zhang2023h2o,li2024snapkv,xiao2024streamingllm,tang2024quest}. \method{} instead selects dependencies while preserving the original operators and state.

\paragraph{Executing computation.}
FlashAttention, FlashMask, and FlashInfer optimize attention kernels \citep{dao2022flashattention,dao2024flashattention2,wang2025flashmask,ye2025flashinfer}. PagedAttention, SGLang, Sarathi-Serve, and DistServe organize memory, reuse, and requests \citep{kwon2023vllm,zheng2024sglang,agrawal2024sarathi,zhong2024distserve}. \method{} selects rows across layers, and our FA2 experiments demonstrate gains alongside kernel optimization. PrefillOnly studies workloads without continued decoding \citep{prefillonly2025}.

\paragraph{Representing information.}
Minimal-state theory distinguishes states through future input--output behavior \citep{nerode1958,hermann1977}. Attention-space bounds \citep{haris2025,kochetkova2026}, sufficient memories under composition \citep{nowak2026}, and Transformer injectivity \citep{nikolaou2025} address related information questions. We characterize finite-horizon value information with expiring windows and conditional recovery of a multilayer prompt suffix. \cref{app:related} gives detailed comparisons.

\section{Discussion}
\vspace{-3pt}
\label{sec:discussion}

\paragraph{Optimize for the generation interface.}
\method{} shows that existing models can serve the same generation interface with less prefill work than dense execution performs. The opportunity comes from asking which values generation will actually consume and tracking their dependencies across layers. This principle connects model structure to serving cost: local windows permit narrow suffixes, while global layers determine how far pruning can propagate. It suggests designing attention layouts and compilers together, so that useful local structure becomes an executable saving.

\paragraph{From latency to resource use.}
For long-context assistants and retrieval-augmented generation, reducing work on each fresh prompt can lower both waiting time and the compute needed to serve repeated requests. Our measured Mistral savings correspond to approximately \textbf{15--75 GPU-hours per million prefills} at the tested lengths, creating potential capacity and cost savings.\footnote{This scales the measured batch-one latency differences linearly; realized provisioning and billing savings depend on the serving workload.} At long context the saving reaches seconds per request, for example 6.3\,s per 256K-token prompt on Laguna-XS.2. On the synthetic FP32 grid, GPU energy per prefill falls by up to $94.14\%$ relative to FLS (\cref{tab:full-grid}).

\paragraph{Beyond the native cache.}
Our information results open a second direction. In the fixed-key model, queries and continuation length determine which value combinations suffice, suggesting exact compact states for workloads with bounded generation. In purely local multilayer decoders satisfying the observability conditions, the prompt logits and future outputs identify information that no exact re-encoding can discard. Exact compact states could be particularly useful for short-answer generation and bounded-length structured outputs. A complementary direction is to integrate dependency planning into inference compilers for other static attention patterns and requested output positions.

\label{maintext:end}
\FloatBarrier

\subsection*{Acknowledgments}
We thank the anonymous reviewers for their thoughtful comments and suggestions. We also thank the National Supercomputing Centre, Singapore (\url{https://www.nscc.sg}) for providing computational resources.

\subsection*{AI use statement}
We used generative AI tools for assisting in the writing of proofs, proposing or refining hypotheses, debugging code, revising the text, and polishing figures. We have not used generative AI tools for providing critical ingredients for proving mathematical claims, generating synthetic data sets, formulating mathematical claims, helping develop theoretical models or conceptual frameworks, designing or providing feedback on research methodology or experiments, implementing methods, assisting with translation, or interpreting results. Cleaning and reformatting datasets and supporting qualitative and thematic data analysis are not applicable to this work. We have reviewed all AI-assisted work. We checked the LLM-revised text and the LLM-assisted proofs, and verified the polished figures against the recorded measurements. We take responsibility for the final content of this work.

\subsection*{Ethics statement}
This work studies exact prefill for existing autoregressive language models and evaluates it on synthetic decoders, publicly released checkpoints, and public text. No human participants or personal data are involved.

\subsection*{Reproducibility statement}
Section~\ref{sec:method} states Theorems~\ref{thm:exact} and~\ref{thm:minimal}, with assumptions and full proofs in Appendix~\ref{app:proofs}; Appendix~\ref{app:behavior} states and proves the results of Section~\ref{sec:behavior}. Operator supports, experimental protocols, and per-configuration results are provided in Appendices~\ref{app:operators}, \ref{app:protocol}, and~\ref{app:results}, and the further experiments in Appendix~\ref{app:further}. Code is available at \repolink.

\begingroup
\raggedright
\renewcommand{\bibfont}{\fontsize{9}{10.5}\selectfont}
\setlength{\bibsep}{2pt}
\nocite{yan2027falsewitnesses,yan2027powering,akgun2026deterministic}

\endgroup

\clearpage
\appendix
\renewcommand{\CThreeTableStyle}{}
\etocdepthtag.toc{appendix}
\begingroup
\etocsettagdepth{main}{none}
\etocsettagdepth{appendix}{subsection}
\etocsettocdepth{subsection}
\etocsettocstyle{\section*{Appendix contents}}{}
\etocstandardlines
\hypersetup{linktoc=all}
\fontsize{9}{10.5}\selectfont
\setlength{\parskip}{0pt}
\makeatletter
\renewcommand*{\l@section}[2]{\addvspace{2pt}\@dottedtocline{1}{0em}{2em}{\bfseries #1}{\bfseries #2}}
\renewcommand*{\l@subsection}[2]{\@dottedtocline{2}{2em}{3em}{#1}{#2}}
\makeatother
\tableofcontents
\endgroup

\section{Execution and Geometry Proofs}
\label[appendix]{app:proofs}

This appendix proves that the retained computations preserve the requested interface, that no further original operations can be deleted, and that the row recurrence and local row counts describe exactly these dependencies.

\paragraph{Setting and assumptions.}
We use the static graph $G=(\mathcal V,\mathcal E)$ and the targets $\Omega=\mathcal O\cup\mathcal C$ of \cref{sec:method}, and abbreviate $S=\cone(\Omega)=\Omega\cup\anc_G(\Omega)$. Fix a legal prompt and the model parameters. For a node $v$, $\pred_G(v)$ denotes its immediate predecessors, and $z_v$ and $\widehat z_v$ denote its values under dense prefill and under \method{}. A node without predecessors is an external input, such as a prompt token or a parameter tensor. Every other node $v$ applies its original deterministic operator $F_v$ to the values of its predecessors, taken in their original order. Both executions use the same external inputs, parameters, masks, absolute positions, and cache conventions. The graph contains every input of every operator and every entry of the continuation state. \method{} changes only which nodes are evaluated, and all equalities below hold in real arithmetic.

\paragraph{Full statements.}
With these assumptions, the two theorems read as follows.
\emph{\Cref{thm:exact}.} Suppose that $G$ contains every input of every operator and every entry of the continuation state. Evaluate $\cone(\Omega)$ with the original deterministic operators, parameters, inputs, masks, absolute positions, and cache conventions, and skip every other node. In real arithmetic, the result equals dense prefill on the requested outputs $\mathcal O$ and continuation state $\mathcal C$. Consequently, every legal continuation produces the same outputs as after dense prefill.
\emph{\Cref{thm:minimal}.} Consider deletion-only schedules that select retained nodes from the static graph and interface alone, and produce the original targets $\Omega$ with their original operators and predecessor values. Every such schedule retains $\cone(\Omega)$, which is therefore the unique inclusion-minimal choice.

\subsection{Equality in Real Arithmetic}

\begin{proof}[Proof of \cref{thm:exact}]
We first show that every retained node keeps its value, and then that equal states give equal continuations.

\textbf{Step 1: Retained operators keep all of their inputs.}
Let $v\in S$ and $u\in\pred_G(v)$. If $v$ is a target, the edge $u\to v$ makes $u$ an ancestor of that target. Otherwise $v$ has a path to some target, and prefixing the edge $u\to v$ gives a path from $u$ to the same target. In both cases $u\in S$, so
\[
\pred_G(v)\subseteq S\qquad\text{for every }v\in S.
\]
Skipping the nodes outside $S$ therefore removes no input of a retained operator and never calls for a replacement value.

\textbf{Step 2: Induction over the retained nodes.}
Since $G$ is acyclic, restricting a topological order of $G$ to $S$ lists the retained nodes as $v_1,\ldots,v_{|S|}$, each after all of its predecessors. An external input has the same value in both executions. For any other node $v_j$, Step~1 shows that all of its predecessors are retained, and the order places them before $v_j$. If they agree, then
\[
\widehat z_{v_j}
=F_{v_j}\bigl((\widehat z_u)_{u\in\pred_G(v_j)}\bigr)
=F_{v_j}\bigl((z_u)_{u\in\pred_G(v_j)}\bigr)
=z_{v_j},
\]
because both sides apply the same operator with the same parameters, mask, and position convention to the same tuple of values. Induction gives $\widehat z_v=z_v$ for every $v\in S$, in particular for every requested output in $\mathcal O$ and every entry of the continuation state $\mathcal C$.

\textbf{Step 3: Induction over a continuation.}
Let $c_0$ and $\widehat c_0$ be the continuation states after dense prefill and after \method{}, meaning the values and metadata that later steps read, not unused memory. Step~2 gives $\widehat c_0=c_0$. For any legal tokens $x_1,\ldots,x_H$, both executions apply the same deterministic decoding step
\[
(y_t,c_t)=D_\theta(c_{t-1},x_t),\qquad
(\widehat y_t,\widehat c_t)=D_\theta(\widehat c_{t-1},x_t),
\]
with fixed parameters $\theta$ and output $y_t$ at step $t$. If $\widehat c_{t-1}=c_{t-1}$, the two steps receive identical arguments, so $\widehat y_t=y_t$ and $\widehat c_t=c_t$. Induction from $\widehat c_0=c_0$ covers every step up to the horizon $H$.

Equal logits yield equal tokens under any deterministic selection rule. Under random sampling, sharing the random draws yields the same tokens, and without shared draws the output distributions agree.
\end{proof}

\subsection{Minimality}

\begin{proof}[Proof of \cref{thm:minimal}]
Let $S'\subseteq\mathcal V$ be the retained set of an admissible deletion-only schedule. Admissibility requires producing every target in $\Omega$ and evaluating each retained node with its original operator on its original predecessor values. A skipped value cannot be replaced by a constant, an algebraic rewrite, or a different state encoding. We show $S\subseteq S'$ and then uniqueness.

\textbf{Step 1: Every target is retained.}
The schedule must produce every requested output and every original state entry, so $\Omega\subseteq S'$. Omitting a target violates this requirement even if another node happens to hold the same value.

\textbf{Step 2: Every ancestor of a target is retained.}
Take $v\in S\setminus\Omega$ and a path
\[
v=v_0\longrightarrow v_1\longrightarrow\cdots\longrightarrow v_J=\omega,
\qquad \omega\in\Omega.
\]
Suppose that $v\notin S'$. Since $\omega\in S'$ by Step~1, the path contains an edge $v_{j-1}\to v_j$ with $v_{j-1}\notin S'$ and $v_j\in S'$. The retained operator at $v_j$ then lacks one of its original inputs, which admissibility forbids. Hence $v\in S'$, and together with Step~1 this gives $S\subseteq S'$.

\textbf{Step 3: The cone is the unique minimal set.}
By \cref{thm:exact}, retaining exactly $S$ is admissible. Every admissible set contains $S$, so any admissible set other than $S$ strictly contains $S$ and is not inclusion-minimal. Hence $S$ is the unique inclusion-minimal retained set.
\end{proof}

\subsection{Row Recurrence}
\label[appendix]{app:recurrence}

\paragraph{Layer interface.}
Write $\mathbf h_{\ell-1,j}$ for input row $j$ of layer $\ell$. The targets of layer $\ell$ are its output rows in $\mathcal R_\ell$ and its entries of the continuation state. The sets $\mathcal A_\ell(i)$ and $\mathcal B_\ell$ are the exact static row supports of the mixer and of the state construction at the chosen graph granularity. All other operations of the layer are position-wise. They may add intermediate nodes but no further input rows.

\begin{lemma}
\label{lem:recurrence}
Under this interface, \cref{eq:recurrence} returns exactly the input rows of layer $\ell$ that belong to the cache-complete cone.
\end{lemma}

\begin{proof}
Let $I_{\ell-1}$ be the input rows that have a path to a target within layer $\ell$, and let
\[
U_{\ell-1}=\mathcal R_\ell\cup \mathcal B_\ell\cup\bigcup_{i\in \mathcal R_\ell}\mathcal A_\ell(i).
\]
We prove both inclusions.

\textbf{Step 1: $I_{\ell-1}\subseteq U_{\ell-1}$.}
A target output $i\in \mathcal R_\ell$ reads its residual input $\mathbf h_{\ell-1,i}$ and its mixer inputs in $\mathcal A_\ell(i)$, and position-wise operations before or after the mixer read no further rows. The state construction reads exactly the rows in $\mathcal B_\ell$. These are all the input rows that the targets depend on.

\textbf{Step 2: $U_{\ell-1}\subseteq I_{\ell-1}$.}
A row in $\mathcal R_\ell$ reaches its own output through the residual path. A row in $\mathcal A_\ell(i)$ with $i\in \mathcal R_\ell$ reaches output $i$ through the mixer. A row in $\mathcal B_\ell$ reaches a state entry through the state construction. These are graph paths rather than single edges, since normalization or projection nodes may lie between an input row and its target.

\textbf{Step 3: Identify the recurrence.}
The two inclusions give $I_{\ell-1}=U_{\ell-1}=\mathcal R_\ell\cup \mathcal P_\ell$. These are exactly the outputs required from layer $\ell-1$, which is \cref{eq:recurrence}. A position-wise output head requesting only row $n$ starts the recurrence at $\mathcal R_L=\{n\}$. Applying the argument layer by layer, with each layer's state targets added, gives the row projection of the whole cone.
\end{proof}

\paragraph{Full-output and K/V work.}
The rows in $\mathcal P_\ell$ need normalization and the key and value projections. Queries, attention outputs, output projections, and the feed-forward block are needed only on $\mathcal R_\ell$. Computing K/V rows at every prompt position therefore does not require full-output work at every position in the same layer.

\FloatBarrier
\subsection{Suffix Lengths}

Suppose that $\mathcal R_\ell=\{n-q_\ell+1,\ldots,n\}$ with $1\le q_\ell\le n$, that each mixer support is the clipped contiguous window $\mathcal A_\ell(i)=\{\max(1,i-\rho_\ell),\ldots,i\}$, and that $\mathcal B_\ell$ is the suffix of length $0\le b_\ell\le n$, empty when $b_\ell=0$. Then
\[
\bigcup_{i\in \mathcal R_\ell}\mathcal A_\ell(i)=\{\max(1,n-q_\ell+1-\rho_\ell),\ldots,n\},
\]
a suffix of length $\min\{n,q_\ell+\rho_\ell\}$ that contains $\mathcal R_\ell$. The union with $\mathcal B_\ell$ is the longer of the two suffixes, which gives \cref{eq:buffer}. If $b_\ell\le q_\ell+\rho_\ell$ in every layer, the recurrence reduces to $q_{\ell-1}=\min\{n,q_\ell+\rho_\ell\}$, and iterating from $q_L=1$ gives \cref{eq:suffix}. Otherwise the longer buffer propagates through the maximum.

A small example shows why the buffer condition matters. With $n\ge5$, $q_\ell=1$, and $\rho_\ell=2$, the mixer needs three input rows. A buffer of $b_\ell=3$ rows adds nothing, whereas $b_\ell=5$ extends the required suffix to five rows. The buffer length, and not only the look-back radius, therefore enters the schedule.

\subsection{Sliced Layers}

Assume the conditions of \cref{eq:counts}. If $n=1$, every layer has one full-output row and $\Lslice=0$. If $n>1$ and $\rho=0$, every layer needs only the last row, so $\Lslice=L$. For $n>1$ and $\rho>0$, let $k=L-\ell$ count the backward steps from the top layer. A layer has fewer than $n$ full-output rows exactly when $1+k\rho<n$, that is, when $k<(n-1)/\rho$. The nonnegative integers satisfying this inequality are $0,\ldots,\lceil(n-1)/\rho\rceil-1$, and at most $L$ of them correspond to layers. This gives \cref{eq:sliced}. For $n>1$, FLS slices the last layer only, so \method{} slices $\Lslice-1$ additional layers.

\subsection{Complete Analytical Grid}
\begin{figure}[!htbp]
\centering
\begingroup
\pgfmathsetlengthmacro{\CThreePanelHeight}{0.3407\linewidth}
\begin{tikzpicture}
\matrix[column sep=16pt,row sep=10pt,inner sep=0pt,nodes={anchor=north,inner sep=0pt}] {
\node {\begin{tabular}{@{}c@{}}{\small\rmfamily\bfseries (a) Analytical surface}\\[3pt]\includegraphics[height=\CThreePanelHeight]{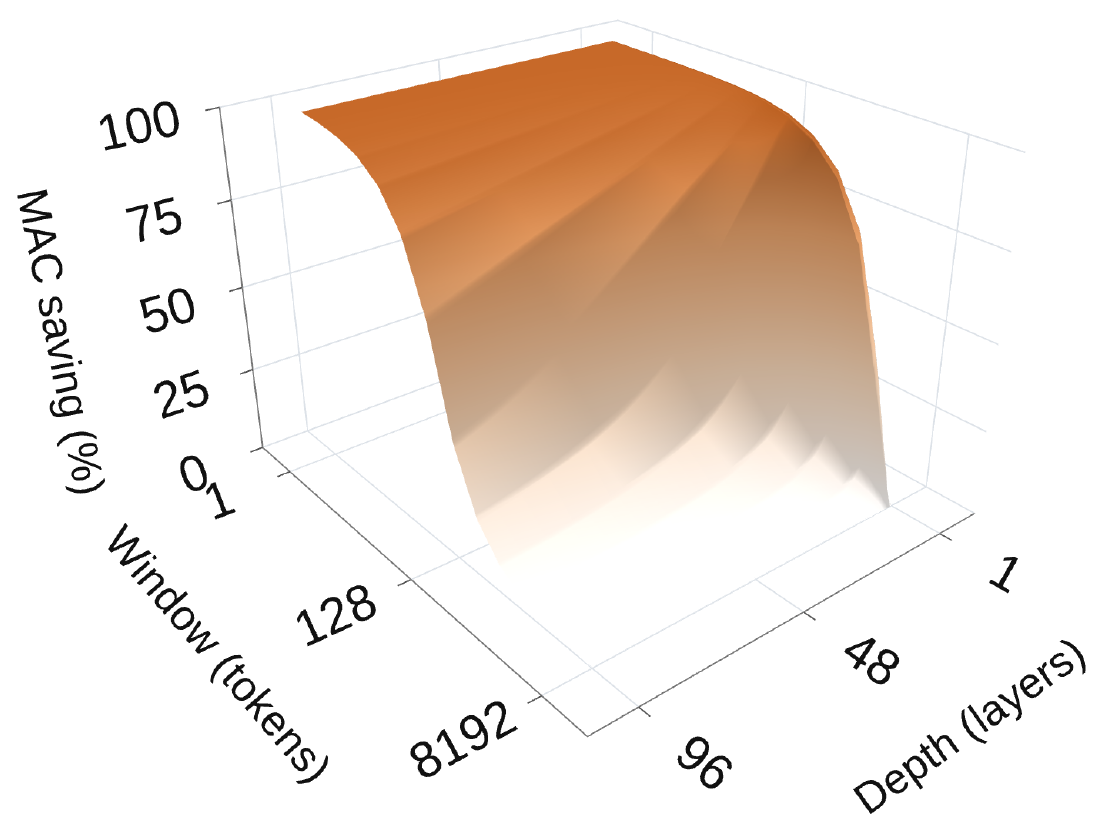}\end{tabular}}; &
\node {\begin{tabular}{@{}c@{}}{\small\rmfamily\bfseries (b) Full analytical grid}\\[3pt]\includegraphics[height=\CThreePanelHeight]{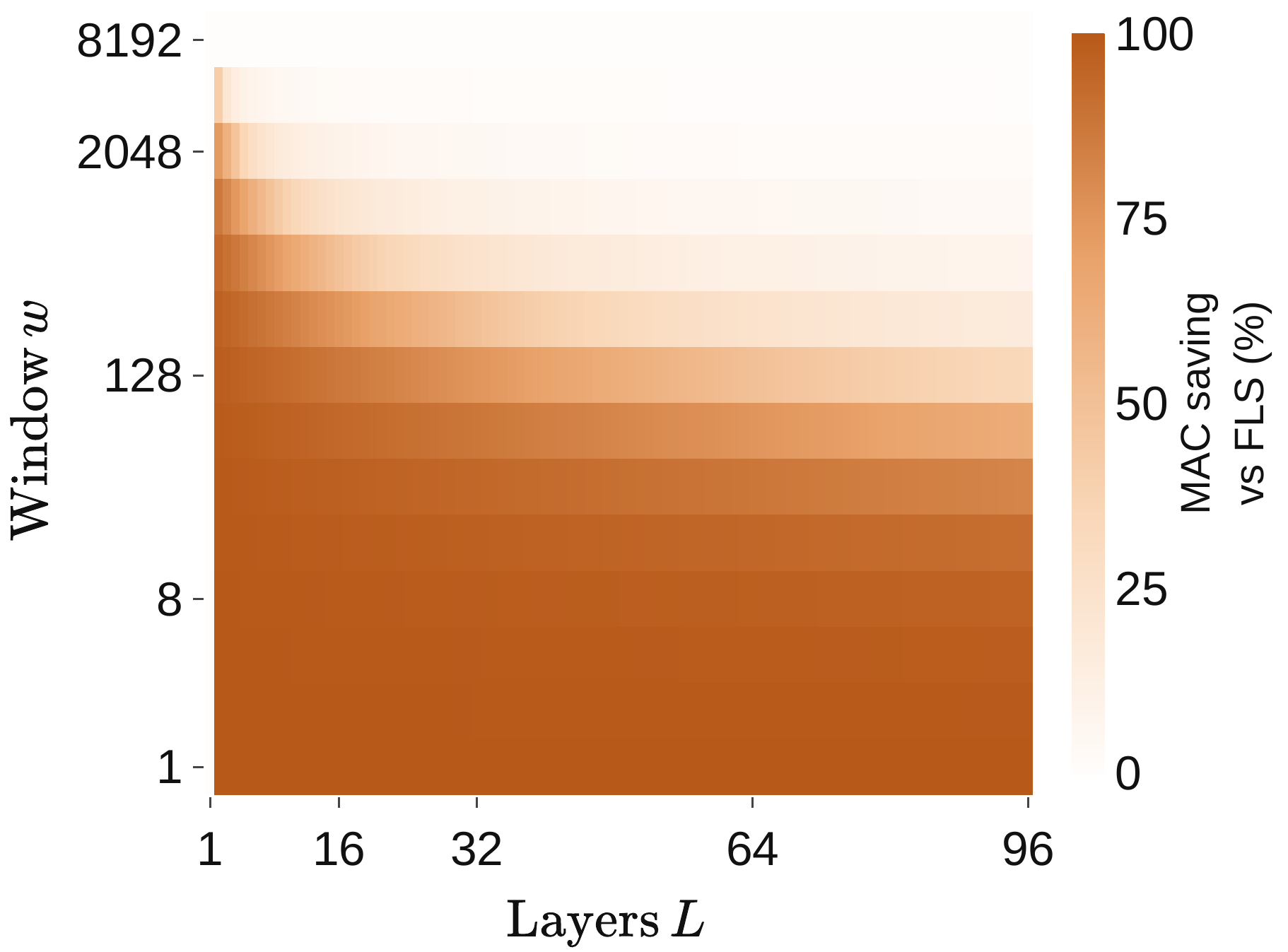}\end{tabular}}; \\
};
\end{tikzpicture}
\endgroup
\caption{\textbf{Depth and window size determine the logical saving over FLS.} FLS denotes final-layer slicing. Both panels show the same 1,344 configurations, $L=1,\ldots,96$ and $w\in\{2^0,2^1,\ldots,2^{13}\}$, with logarithmic window axes. Each value is $100(1-M^{\mathrm{C3P}}/M^{\mathrm{FLS}})$, where $M$ sums \cref{eq:mac} over layers and includes the output head. We fix $n=8192$, $d=512$, $\dkv=128$, $\dff=2048$, and $\nvoc=512$, and every schedule keeps the same rolling buffer cache of $\min(n,w-1)$ rows per layer.}
\label{fig:theory-map}
\end{figure}

\label[appendix]{app:analytic-grid}
\cref{fig:theory-map} evaluates the logical work of \cref{eq:mac} on a finer grid of depths and windows than the measurements.

\FloatBarrier
\section{Operator Supports and Mixed Stacks}
\label[appendix]{app:operators}

The suffix formulas in \cref{sec:geometry} describe local attention. Real decoders can also contain global attention and causal convolutions. We give the input positions and stored values that these operators require, then apply the same dependency recurrence to the evaluated architectures.

\subsection{Mixer and State Supports}

The mixer support is the set of input positions read by an output row; the state support is the set needed to construct values read by later decoding. \cref{tab:supports} lists both, with every interval intersected with the prompt positions $\{1,\ldots,n\}$. A physical buffer can allocate additional capacity, but only entries read by a legal future step contribute to the state support.

\begin{table}[htbp]
\centering
\caption{\textbf{Mixer supports and state supports play separate roles.} The window size $w_\ell$ includes the current position. For a convolution, $w_\ell$ is the kernel width. A suffix buffer is sized by what later decoding steps actually read.}
\label{tab:supports}
\CThreeTableStyle
\begin{tabular}{@{}p{.25\linewidth}p{.25\linewidth}p{.42\linewidth}@{}}
\toprule
Operator & Mixer support $\mathcal A_\ell(i)$ & State support $\mathcal B_\ell$ \\
\midrule
Causal local attention & $[i-w_\ell+1,i]$ & Suffix of keys and values read by later steps \\
Causal global attention & $[1,i]$ & All prompt keys and values \\
Causal convolution & $[i-w_\ell+1,i]$ & Native buffer of recent projected inputs \\
Position-wise operation & $\{i\}$ & Empty unless its interface stores state \\
\bottomrule
\end{tabular}
\end{table}

Position-wise preprocessing remains necessary on every projection path that survives. RMSNorm or LayerNorm over the features of one row does not mix positions, so it can be evaluated on the required rows only. The feed-forward block and the residual update are needed only for rows in $\mathcal R_\ell$. A K/V row still needs the normalization and projections that produce its original keys and values.

Grouped-query attention changes the number of key/value heads, not the positions that a query reads \citep{ainslie2023gqa}. The executor keeps the original mapping from query heads to key/value heads, and $\dkv$ denotes the actual total key/value width. Rotary position embeddings keep their original absolute positions \citep{su2021roformer}. Storing a suffix compactly in memory must not relabel its positions, change a position-dependent scaling, or alter the causal mask. The schedule selects existing rows and preserves their identities.

A causal convolution needs both its receptive field and the stored projected inputs read by incremental decoding. For kernel width three, output $i$ reads positions $i-2$, $i-1$, and $i$. An implementation may allocate a three-row buffer even though its look-back radius is two. The state support follows the buffer's read and update order, rather than its allocated capacity. With one required output row, the three-row mixer expansion already covers either a two-row or a three-row suffix. A larger readable buffer would propagate through the maximum in \cref{eq:buffer}.

\subsection{Global Layers}
\label[appendix]{app:global}

A global layer needs every prompt key and value, but it can still restrict its own full-output work. Let $\ell_{\mathrm g}$ be the last global-attention layer, with only contiguous local mixers above it whose buffers satisfy $b_\ell\le q_\ell+\rho_\ell$. The required output suffix of layer $\ell_{\mathrm g}$ then has length
\begin{equation}
q_{\ell_{\mathrm g}}=\min\Bigl\{n,\,1+\sum_{\ell'=\ell_{\mathrm g}+1}^{L}\rho_{\ell'}\Bigr\}.
\label{eq:global}
\end{equation}
Because layer $\ell_{\mathrm g}$ caches every prompt position, $\mathcal P_{\ell_{\mathrm g}}=\{1,\ldots,n\}$, and \cref{eq:recurrence} gives $\mathcal R_{\ell_{\mathrm g}-1}=\{1,\ldots,n\}$. Every layer below $\ell_{\mathrm g}$ is therefore computed in full, while the full-output work of layer $\ell_{\mathrm g}$ is restricted to $\mathcal R_{\ell_{\mathrm g}}$.

Here the continuation state does not enlarge the arithmetic, because the last query of layer $\ell_{\mathrm g}$ already reads every prompt key and value. Execution installs the full original cache of layer $\ell_{\mathrm g}$ for subsequent decoding.

\subsection{Evaluated Models}
\label[appendix]{app:models}

\cref{tab:architectures} lists the evaluated models and the architecture example from the introduction, and \cref{tab:further-architectures} adds the hybrid models of \cref{app:further-models}. Window sizes include the current query position; the support sets follow the causal mask and the values read by incremental decoding.

\begin{table}[htbp]
\centering
\caption{\textbf{Architectures with local operators and their role in this paper.} Layers are numbered from one throughout the paper.}
\label{tab:architectures}
\CThreeTableStyle
\begin{tabular}{@{}>{\raggedright\arraybackslash}p{.2\linewidth}>{\raggedright\arraybackslash}p{.49\linewidth}>{\raggedright\arraybackslash}p{.24\linewidth}@{}}
\toprule
Model & Architecture & Role here \\
\midrule
Mistral-7B & 32 sliding-window attention layers, window size 4,096 \citep{jiang2023mistral} & BF16 prefill measurements \\
Gemma-3-4B & 34 layers, five local layers per global layer, local window size 1,024 \citep{gemmateam2025gemma3} & BF16 prefill measurements \\
LFM2-2.6B & 30 layers mixing full attention and width-three causal convolutions \citep{amini2025lfm2} & BF16 prefill measurements \\
gpt-oss & Alternating banded and dense attention \citep{openai2025gptoss} & Architecture example \\
\bottomrule
\end{tabular}
\end{table}

The evaluated Gemma-3-4B configuration has eight query heads, four key/value heads, and head dimension 256. Its last global layer is layer 30 and is followed by four local layers. \method{} can therefore restrict the full-output work of layers 30 to 34, five of the 34 layers, while the full cache of layer 30 keeps every earlier layer dense.

The evaluated LFM2-2.6B configuration has full-attention layers 3, 6, 10, 14, 18, 22, 25, and 28. Its final two layers are causal convolutions of width three with native buffers allocated for three projected-input rows. Tracing back from the output gives one row at the top, three rows at the interface below it, and five full-output rows at the last attention layer, whose full cache keeps every earlier layer dense. \method{} therefore restricts three of the 30 layers, and the same recurrence handles the attention and convolution states together.

Mistral-7B has no global layer, but its 4,096-token window covers the prompt after a few backward steps. \cref{app:mistral-sdpa} derives the resulting sliced-layer counts and logical savings for the tiled-SDPA measurements. \cref{sec:mistral} evaluates the schedule on FlashAttention-2.

\section{Experimental Protocols}
\label[appendix]{app:protocol}

The protocols below specify the synthetic model, the timing and memory boundaries, and the inputs and aggregation used for each pretrained-model comparison.

\subsection{Synthetic Model and Checks}
\label[appendix]{app:synthetic}

The synthetic model implements exactly the operators of the local analysis. Every layer has pre-normalization, rotary positions, grouped-query causal local attention, and a gated SiLU feed-forward block. Dense prefill, FLS, and \method{} share the weights, masks, positions, query tiling, and rolling buffer cache, and the planner changes only their row sets. Their common executor calls PyTorch SDPA with explicit Boolean local masks and repeated key/value heads, using 128-row query tiles on the GPU.

The GPU grid fixes $n=8192$, $d=512$, $\dkv=128$, $\dff=2048$, $\nvoc=512$, eight query heads, and two key/value heads. Each of the 25 configurations of \cref{sec:setup} uses three independent random initializations, giving 75 cases in total. The context is long enough to contain the prompt and eight fixed continuation inputs.

An independent CPU oracle checks the row schedule without calling the planner or the tiled attention. It evaluates dense attention with explicit contractions and softmax and recomputes the whole prefix for each continuation input. Eight small configurations include the example of \cref{fig:concept} ($n=12$, $L=9$, $w=3$), a one-token prompt, a single layer, self-only attention, and windows at or beyond the prompt length. Two random initializations, three schedules, and two precisions give 96 combinations, each checked at the prompt and at four fixed continuation inputs (\cref{tab:cpu}).

\begin{table}[htbp]
\centering
\caption{\textbf{Observed errors in the independent CPU checks.} Each precision covers 48 combinations of schedule, configuration, and seed. Cache errors include keys and values at every layer.}
\label{tab:cpu}
\CThreeTableStyle
\begin{tabular}{@{}lrrl@{}}
\toprule
Precision & Max logit absolute error & Max K/V absolute error & Absolute / relative tolerance \\
\midrule
FP64 & $6.66\times10^{-16}$ & $8.88\times10^{-16}$ & $10^{-10}$ / $10^{-9}$ \\
FP32 & $4.17\times10^{-7}$ & $5.96\times10^{-7}$ & $2\times10^{-5}$ / $2\times10^{-4}$ \\
\bottomrule
\end{tabular}
\end{table}

The CPU checks also verify shapes, cache positions, and finite values. Negative controls reject corrupted keys, wrong cache positions, and non-finite logits, and a horizon check rejects a continuation beyond the declared context. Separately, explicit enumeration of the row graph covers 1,764 local, global, and mixed configurations, and fixed-order FP64 execution checks 108 instances.

On the GPU, the FP32 checks compare FLS and \method{} with dense prefill on the same inputs before timing, at the prompt and at eight fixed continuation inputs. This gives 1,350 output comparisons and 33,480 per-layer cache comparisons, all passing absolute and relative tolerances of $2\times10^{-5}$ and $2\times10^{-4}$. The largest \method{} logit and key/value errors are $1.90735\times10^{-6}$ and $3.81470\times10^{-6}$.

\subsection{Timing, Memory, and Statistics}
\label[appendix]{app:statistics}

The synthetic FP32 measurements use A100-SXM4-40GB GPUs with TF32 disabled. PyTorch SDPA chooses its backend automatically for the explicit local mask. All schedules for a given case run on the same device.

Every timed call starts and ends with device synchronization. After five warm-up calls per schedule, each synthetic case receives 20 repetitions of all three schedules in random order. The timed region includes planning, embeddings, projections, tiled attention, cache cloning and installation, and the final-row readout, and it excludes model loading, tokenization, validation, and later decoding. The Mistral timings use the same boundary.

Paired ratios give every repetition and seed a defined role. Let $T^{\mathrm{FLS}}_{s,r}$ and $T^{\mathrm{C3P}}_{s,r}$ be the FLS and \method{} latencies of repetition $r$ for seed $s$ in one configuration. The reported speedup is
\begin{equation}
\gamma_s=\exp\Bigl(\frac{1}{20}\sum_{r=1}^{20}\log\frac{T^{\mathrm{FLS}}_{s,r}}{T^{\mathrm{C3P}}_{s,r}}\Bigr),
\qquad
\gamma=\exp\Bigl(\frac{1}{3}\sum_{s=1}^{3}\log\gamma_s\Bigr).
\label{eq:timing-stat}
\end{equation}
For Mistral, a text fragment takes the role of a seed. For the tiled-SDPA measurements, reported Mistral latencies are the median over fragments of each fragment's median time. The FA2 measurements report arithmetic mean latencies and retain the same paired geometric speedup statistic.

Peak memory uses the same maximum-based rule for both synthetic precisions. For each schedule and seed, the recorded peak is the maximum over repetitions, and a configuration uses the maximum across seeds:
\begin{equation}
100\Bigl(1-\frac{\max_s m^{\mathrm{C3P}}_s}{\max_s m^{\mathrm{FLS}}_s}\Bigr),
\label{eq:memory-stat}
\end{equation}
where $m_s$ is the peak number of bytes allocated through the PyTorch allocator. All synthetic schedules hold the same parameters and cache payload, so the saving comes from execution allocations.

\subsection{Mistral with FlashAttention-2}
\label[appendix]{app:fa2-protocol}

The FA2 timing measurements use Mistral-7B, BF16, batch one, and an A100 40GB. Prompt lengths are 16,384 and 32,512, each using the same three fixed text fragments, labeled Prompts 1--3. The four methods are HF--FA2*, Dense, FLS, and \method{}, with the common window convention specified below. Five warm-up calls precede 20 paired repetitions per method and text. There are $2\times3\times4\times20=480$ timed calls. All methods produce last-position logits and an installed cache, and their timing includes the padding and handoff needed to complete that interface. The aggregate uses all paired repetitions.

\paragraph{Window and query alignment.}
HF--FA2* uses the same local causal support $\{\max(1,i-w+1),\ldots,i\}$ at absolute query position $i$, with $w=4096$. In the shared executor, absolute-position alignment places queries into 128-row blocks. Any added query rows have discarded outputs, and their computation is included in timing. In particular, the final FLS and \method{} layers each evaluate one requested query together with 127 dummy queries. The window convention and query padding are included in the comparator definitions and timing.

\paragraph{Intervals and comparators.}
Mean latency is the arithmetic mean of the recorded times. Speedup is the geometric mean of paired baseline/\method{} ratios, with equal weight for each of the three texts. The reported 95\% intervals use 10,000 paired bootstrap resamples within each text and condition on those fixed texts. The fastest baseline is selected from the three comparators defined above by minimum geometric mean latency, and this selection is repeated inside every bootstrap resample. FLS is the fastest in each measured case and in both length aggregates. \cref{tab:fa2-timings,tab:fa2-comparisons} report the per-prompt results and aggregates.

\subsection{Additional Backends and Hybrid Models}
\label[appendix]{app:pretrained-protocol}

The tiled-SDPA measurements evaluate BF16 \nolinkurl{mistralai/Mistral-7B-v0.1}, with prompts of 8,192, 16,384, and 32,736 tokens drawn from three fixed WikiText validation fragments at each length \citep{merity2016wikitext}. Each of the nine cases has 20 paired repetitions of matched HF, dense, FLS, and \method{}.

Gemma uses the instruction-tuned \nolinkurl{unsloth/gemma-3-4b-it} checkpoint, with three fixed text fragments at each prompt length of 32K, 64K, and 128K tokens. These lengths use 3, 2, and 1 warm-up calls and 20, 10, and 6 paired repetitions per fragment, respectively. Its tiled SDPA implementation uses 1,024-row query tiles, and its comparator, native Hugging Face SDPA, is the fastest measured baseline for every fragment. LFM2 uses \nolinkurl{LiquidAI/LFM2-2.6B}, with three fixed text fragments at each prompt length of 8K, 16K, and 32K tokens. Each case has three warm-up calls and ten paired repetitions of native SDPA, FLS, and \method{}. Both models use BF16 on A100 GPUs with TF32 disabled, synchronize the device around timed regions, and draw text from the WikiText-2 raw validation split. For these two models we report median speedup estimates and the maximum peak-memory ratio across the three fragments.

\section{Additional Results}
\label[appendix]{app:results}

The complete results follow the experimental questions in \cref{sec:experiments}: the synthetic geometry, optimized-kernel gains, and the effect of mixed architectures. We also report the Mistral comparison using tiled SDPA.

\subsection{Complete Synthetic Grid}
\label[appendix]{app:bf16}

The BF16 measurements repeat every configuration and seed of the FP32 grid with the same three schedules and 20 paired repetitions, 4,500 timings in total, aggregated as in \cref{app:statistics}. Its largest speedup is $9.886\times$ at $L=8$, $w=32$, and its largest memory saving is $78.53\%$ at $L=4$, $w=32$, so BF16 keeps the pattern of the FP32 grid. \cref{tab:full-grid} places both precisions next to the logical MAC saving and the GPU energy saving.

\paragraph{GPU energy.}
An independent FP32 experiment measures energy on the same 25 configurations and three seeds, with three batches for each schedule and seed. A batch reads the cumulative NVML energy counter of the GPU before and after its prefill calls and divides the difference by the number of completed calls. The three batches of a schedule and seed are averaged to give $e_s$, and \cref{tab:full-grid} reports
\begin{equation}
100\Bigl[1-\exp\Bigl(\frac{1}{3}\sum_{s=1}^{3}\log\frac{e^{\mathrm{C3P}}_s}{e^{\mathrm{FLS}}_s}\Bigr)\Bigr].
\label{eq:energy-saving}
\end{equation}
The energy saving reaches $94.14\%$ at $L=4$, $w=32$ and follows the logical saving across the grid.

\begin{table}[htbp]
\centering\CThreeTableStyle
\caption{\textbf{Complete synthetic performance grid.} All savings and speedups are relative to FLS at the same configuration, with $n=8192$. The MAC saving is analytical. Speedup, peak allocated-memory saving, and GPU energy saving are measured, the energy in the independent FP32 experiment. Full-window speed ratios keep four decimals.}
\label{tab:full-grid}
\begin{tabular}{@{}rrrrrrrr@{}}
\toprule
$L$ & $w$ & MACs saved & \multicolumn{2}{c}{Speedup ($\times$)} & \multicolumn{2}{c}{Peak memory saved} & Energy saved \\
 & & (\%) & FP32 & BF16 & FP32 (\%) & BF16 (\%) & FP32 (\%) \\
\midrule
4 & 32 & 99.21 & 10.018 & 8.863 & 80.30 & 78.53 & 94.14 \\
4 & 128 & 96.81 & 8.977 & 7.851 & 77.06 & 75.13 & 91.97 \\
4 & 512 & 87.22 & 5.533 & 4.653 & 65.13 & 63.74 & 83.93 \\
4 & 2048 & 47.01 & 1.769 & 1.785 & 18.38 & 17.99 & 42.70 \\
4 & 8192 & 0.00 & 1.0002 & 0.9999 & 0.00 & 0.00 & 1.85 \\
\addlinespace[2pt]
8 & 32 & 98.46 & 10.647 & 9.886 & 68.10 & 66.92 & 93.95 \\
8 & 128 & 93.72 & 7.783 & 7.184 & 62.30 & 61.21 & 89.25 \\
8 & 512 & 74.73 & 3.533 & 3.189 & 39.27 & 38.54 & 72.57 \\
8 & 2048 & 20.18 & 1.227 & 1.219 & 1.37 & 1.35 & 19.84 \\
8 & 8192 & 0.00 & 0.9999 & 0.9997 & 0.00 & 0.00 & -2.02 \\
\addlinespace[2pt]
16 & 32 & 96.95 & 9.774 & 9.254 & 51.83 & 51.08 & 92.44 \\
16 & 128 & 87.53 & 5.402 & 5.205 & 42.16 & 41.46 & 83.92 \\
16 & 512 & 49.70 & 1.904 & 1.832 & 4.29 & 4.23 & 46.16 \\
16 & 2048 & 9.42 & 1.095 & 1.094 & 1.06 & 1.04 & 9.52 \\
16 & 8192 & 0.00 & 1.0000 & 1.0001 & 0.00 & 0.00 & 0.78 \\
\addlinespace[2pt]
32 & 32 & 93.92 & 7.729 & 7.465 & 33.81 & 33.62 & 89.81 \\
32 & 128 & 75.12 & 3.341 & 3.281 & 20.12 & 19.45 & 71.85 \\
32 & 512 & 24.05 & 1.299 & 1.284 & 0.95 & 0.95 & 23.38 \\
32 & 2048 & 4.56 & 1.044 & 1.046 & 0.72 & 0.71 & 3.40 \\
32 & 8192 & 0.00 & 1.0000 & 1.0000 & 0.00 & 0.00 & 0.14 \\
\addlinespace[2pt]
64 & 32 & 87.86 & 5.412 & 5.253 & 18.10 & 18.01 & 83.38 \\
64 & 128 & 50.31 & 1.884 & 1.870 & 1.04 & 0.66 & 45.99 \\
64 & 512 & 11.84 & 1.128 & 1.136 & 0.59 & 0.60 & 12.09 \\
64 & 2048 & 2.24 & 1.021 & 1.020 & 0.44 & 0.44 & 2.16 \\
64 & 8192 & 0.00 & 0.9999 & 1.0000 & 0.00 & 0.00 & 0.06 \\
\bottomrule
\end{tabular}
\end{table}
\FloatBarrier

\subsection{Complete FA2 Timing Results}
\label[appendix]{app:fa2-results}

\cref{tab:fa2-timings,tab:fa2-comparisons} give the full latency summaries and comparator-specific gains behind \cref{fig:mistral}. Each aggregate combines the three texts of one prompt length. The measured speedup over FLS ranges from $1.0448\times$ to $1.0452\times$ at 16,384 tokens and from $1.1184\times$ to $1.1191\times$ at 32,512 tokens. The speedup intervals for every individual case remain above one.

\begin{table}[htbp]
\centering\CThreeTableStyle
\caption{\textbf{Complete FA2 prefill latency in milliseconds.} Arithmetic means over 20 repetitions per method and text, or 60 for each length aggregate. HF--FA2* is the window-corrected Hugging Face comparator.}
\label{tab:fa2-timings}
\begin{tabular}{@{}rrrrrr@{}}
\toprule
Prompt tokens & Prompt & HF--FA2* & Dense & FLS & C3P \\
\midrule
16,384 & 1 & 1324.08 & 1312.50 & 1272.41 & 1217.40 \\
16,384 & 2 & 1315.32 & 1303.70 & 1264.12 & 1209.94 \\
16,384 & 3 & 1323.86 & 1315.74 & 1272.71 & 1217.64 \\
16,384 & All three & 1321.09 & 1310.65 & 1269.75 & 1214.99 \\
32,512 & 1 & 2629.78 & 2607.95 & 2527.97 & 2260.29 \\
32,512 & 2 & 2648.81 & 2627.90 & 2546.47 & 2275.43 \\
32,512 & 3 & 2631.93 & 2608.90 & 2528.87 & 2260.94 \\
32,512 & All three & 2636.84 & 2614.92 & 2534.43 & 2265.55 \\
\bottomrule
\end{tabular}
\end{table}

\begin{table}[htbp]
\centering\CThreeTableStyle
\caption{\textbf{C3P speedups on FA2.} Paired geometric means with 95\% confidence intervals from 10,000 within-text paired bootstrap resamples. Saved latency is the difference of arithmetic means.}
\label{tab:fa2-comparisons}
\begin{tabular}{@{}rlrrr@{}}
\toprule
Prompt tokens & Comparator & Speedup & 95\% CI & Saved ms \\
\midrule
16,384 & HF--FA2* & $1.0873\times$ & $[1.0868, 1.0878]$ & 106.10 \\
16,384 & Dense & $1.0787\times$ & $[1.0772, 1.0811]$ & 95.66 \\
16,384 & FLS (fastest) & $1.0451\times$ & $[1.0445, 1.0456]$ & 54.75 \\
32,512 & HF--FA2* & $1.1639\times$ & $[1.1629, 1.1646]$ & 371.29 \\
32,512 & Dense & $1.1542\times$ & $[1.1533, 1.1549]$ & 349.36 \\
32,512 & FLS (fastest) & $1.1187\times$ & $[1.1179, 1.1194]$ & 268.88 \\
\bottomrule
\end{tabular}
\par\smallskip\begin{minipage}{\linewidth}\footnotesize The fastest of the three comparators is reselected within each bootstrap resample. FLS is fastest in all six measured cases and both length aggregates. The intervals condition on these three fixed texts.\end{minipage}
\end{table}

\FloatBarrier

\subsection{Mistral with Tiled SDPA}
\label[appendix]{app:mistral-sdpa}

We apply the same schedule to the pretrained Mistral-7B-v0.1 \citep{jiang2023mistral}, whose 32 layers all use a 4,096-token window. Prompts of 8,192, 16,384, and 32,736 tokens come from three fixed WikiText validation fragments per length \citep{merity2016wikitext}. Four BF16 schedules each receive 20 paired repetitions per fragment, 720 timings in total. Dense, FLS, and \method{} share one executor that runs the Hugging Face modules layer by layer on the selected rows with the tiled attention above. Dense denotes this shared executor without row removal. The fourth schedule, matched HF, is the Hugging Face forward pass with its attention call and final cache replaced by the same tiled attention and rolling buffer cache. FLS is again the fastest baseline, $3.1$--$3.5\%$ faster than dense and matched HF.

\begin{figure}[t]
\centering
\begin{tikzpicture}
\node[inner sep=0]{\includegraphics[width=.52\linewidth]{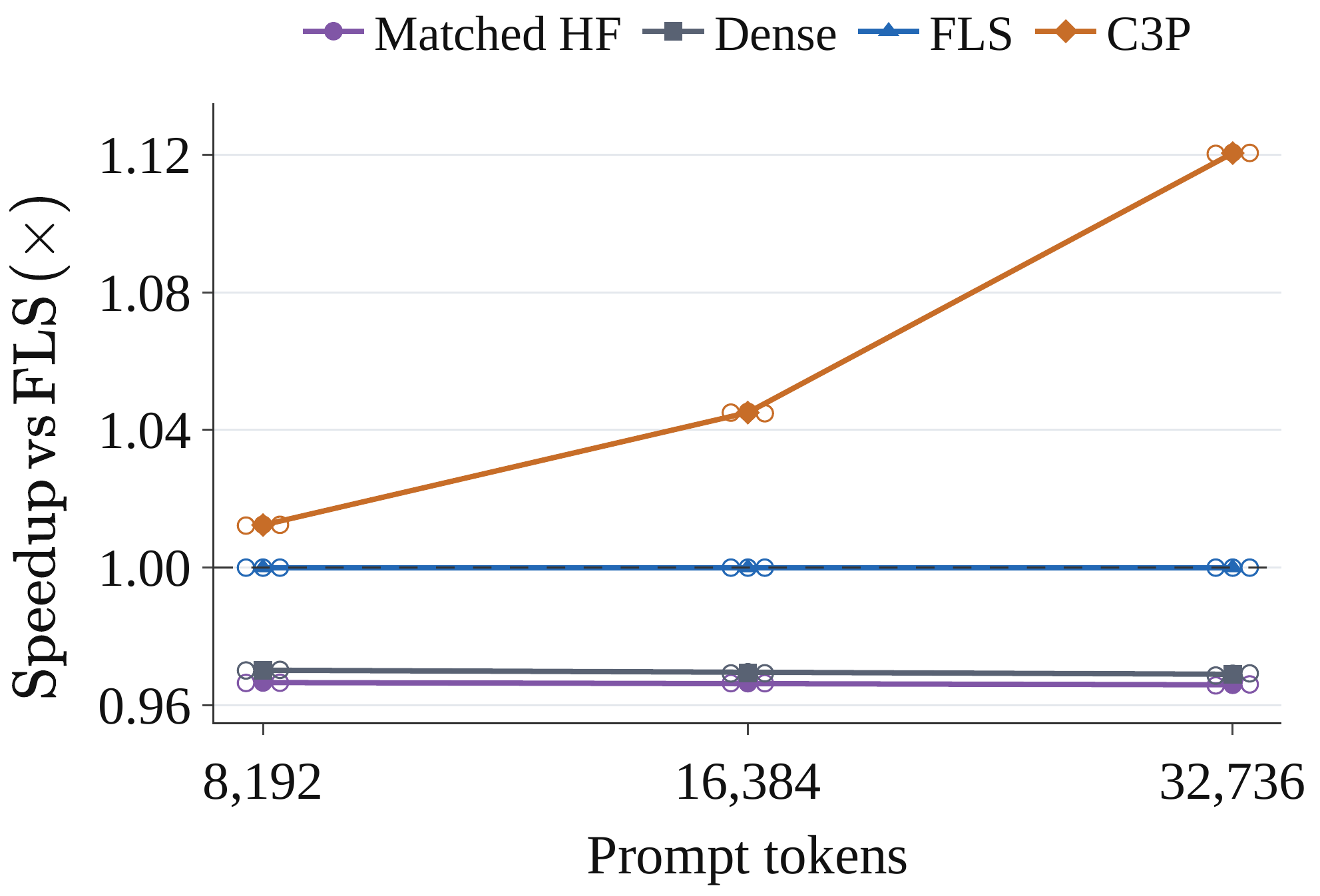}};
\end{tikzpicture}
\caption{\textbf{Mistral-7B prefill gains grow with prompt length.} BF16 Mistral-7B-v0.1 on an A100, with speed normalized to FLS. Each length uses three text fragments and 20 paired repetitions per fragment and schedule. Lines connect geometric means of paired speed ratios across fragments, and markers show individual fragments. Dense denotes prefill in the shared executor without row removal. Matched HF denotes the Hugging Face forward pass with matched tiled attention and rolling cache; FLS denotes final-layer slicing. All four schedules use the same attention kernel and cache conventions.}
\label{fig:mistral-sdpa}
\end{figure}

\method{} runs $1.012\times$, $1.045\times$, and $1.120\times$ faster than FLS at the three lengths, with median prefill times of 1.190, 2.504, and 4.862 seconds (\cref{fig:mistral-sdpa} shows every fragment). The MAC counts account for the observed gains and their growth with prompt length. With $\rho=4095$, \cref{eq:sliced} gives $\Lslice=3$, 5, and 8 of the 32 layers, and the sliced layers nearest the prompt start lose few rows. Evaluating \cref{eq:mac} with the Mistral dimensions $d=4096$, $\dkv=1024$, $\dff=14336$, and $\nvoc=32000$, \method{} needs $1.50\%$, $4.67\%$, and $11.09\%$ fewer MACs than FLS, which corresponds to MAC ratios of $1.015\times$, $1.049\times$, and $1.125\times$. Each measured speedup lies within $0.4\%$ of this ratio, and the measured time saving amounts to $81$--$97\%$ of the logical saving.

\FloatBarrier

\subsection{Gemma-3-4B and LFM2-2.6B}
\label[appendix]{app:hybrid}

\cref{tab:hybrid-detail} reports both hybrid models with the comparator of each protocol. Gemma's speedups and memory ratios are relative to native Hugging Face SDPA, the fastest measured Gemma baseline, and LFM2's are relative to FLS. Each memory ratio is the maximum across the three fragments.

\begin{table}[htbp]
\centering\CThreeTableStyle
\caption{\textbf{BF16 prefill of the hybrid architectures.} All cases use an A100 and three text fragments per prompt length. Paired repeats are totals over the fragments. Speedups are median aggregates, and peak ratios are maxima across fragments. K denotes 1,024 tokens.}
\label{tab:hybrid-detail}
\textbf{Gemma-3-4B}\par\medskip
\begin{tabular}{@{}rrrr@{}}
\toprule
Prompt & Paired repeats & Speedup / native HF & Peak ratio / native HF \\
\midrule
32K & 60 & $1.115\times$ & 0.9975 \\
64K & 30 & $1.134\times$ & 0.9977 \\
128K & 18 & $1.152\times$ & 0.9981 \\
\bottomrule
\end{tabular}
\par\bigskip\textbf{LFM2-2.6B}\par\medskip
\begin{tabular}{@{}rrrrr@{}}
\toprule
Prompt & Paired repeats & Speedup / FLS & Speedup / native HF & Peak ratio / FLS \\
\midrule
8K & 30 & $1.067\times$ & $1.101\times$ & 0.9972 \\
16K & 30 & $1.073\times$ & $1.107\times$ & 0.9950 \\
32K & 30 & $1.081\times$ & $1.113\times$ & 0.9918 \\
\bottomrule
\end{tabular}
\end{table}

\FloatBarrier

\section{Statements and Proofs for Sufficient Continuation State}
\label[appendix]{app:behavior}

This appendix states and proves the results summarized in \cref{sec:behavior}. All equalities use real arithmetic. An observation is the complete logit vector after each externally supplied continuation token. Positions, prompt length, model parameters, and the legal remaining horizon $H$ are fixed. The legal input set is shared by compared states and closed under prefixes, and the constructions below use token strings of the stated lengths. Write $c\sim_H c'$ when every legal continuation of length at most $H$ has the same logit trace from the two states.

A sufficient initial encoding may change the representation and permit arbitrary later recomputation. It includes every initially prompt-dependent resource available during decoding, such as a retained prompt or reusable prompt-boundary logits. Dimension statements concern continuous encoders on a stated open domain, and bit counts concern arbitrary encodings of reachable states.

In the one-layer results, $b$ is the number of cached rows, $J$ is the number of distinct possible queries, and $r$ is the rank of the linear logit readout. For a stack, $d$ is the hidden width, $\rho_\ell$ is the look-back radius of layer $\ell$, $\Delta_\ell=\sum_{i=1}^{\ell}\rho_i$, $\Delta=\Delta_L$, and $s=\min(n,\Delta)$. Norms are Euclidean or their induced matrix operator norms.

\subsection{Statements and Intuition}
\label[appendix]{app:behavior-statements}

\begingroup
The experiments accelerate prefill while handing the decoder its original cache. Our execution theorem fixes that representation; we now ask whether changing it could save storage as well. An exact alternative must support the same future logits, but it can combine values that future outputs never distinguish. Consider uniform attention, which averages three cached scalar values and the current token's value. The caches $(1,-1,0)$ and $(0,0,0)$ produce the same next attention output for every supplied token, since their sums agree. At the following step, their oldest entries expire, leaving old-value sums of $-1$ and $0$, respectively. Identical appended tokens then give different attention outputs. Thus \textbf{reading a cached value does not imply that it must be stored separately}: the required information depends on how far decoding continues.

\begin{definition}[Exact prefill]
\label{def:cache-complete}
A prefill execution is \emph{exact} if it returns the same requested outputs as dense prefill, together with a state under which every legal continuation produces the same outputs as after dense prefill.
\end{definition}

An exact prefill needs a state equivalent to the dense one over the remaining legal horizon. To make this precise for a finite horizon $H$, fix the model, prompt length, positions, and legal continuation inputs. Let $F(c,u)$ be the sequence of full logit vectors from state $c$ under a supplied token sequence $u$. Two states are \emph{equivalent through $H$ steps} when
\begin{equation}
 c\sim_H c'\quad\Longleftrightarrow\quad
 F(c,u)=F(c',u)\ \text{for every legal }u\text{ with }1\leq |u|\leq H.
 \label{eq:beh-equivalence}
\end{equation}
A \emph{sufficient encoding} stores enough information to reproduce all these traces. States with identical future behavior can share an encoding. We measure storage by its number of real coordinates, including any prompt or prompt logits kept for later reuse. The dimension results allow cache values or prompt input vectors to vary over an open domain, so every coordinate can change slightly, and require the encoder to depend continuously on these variables. Continuity means that small changes in the original values cause small changes in the stored coordinates; dimension then measures how many independently variable components the encoding can preserve.

\paragraph{One layer with fixed keys.}
Fixing the keys makes the dependence on cached values linear. Consider an attention layer with window $b+1$ and $b\geq1$ cached rows, oldest first. Initial keys $\mathbf k_j$ are fixed and known; values $\mathbf v_j\in\mathbb R^{d_v}$ vary. Appended queries, keys, and values depend only on the supplied token and position. Each token has a position-independent query in a fixed finite set $\mathbf q_1,\ldots,\mathbf q_J$, each available at every step, and every token sequence through $H$ is legal. The logits are $\mathbf g_t(u)+W_{\mathrm{logit}}\mathbf o_t$, where $\mathbf o_t$ is the attention output and $\mathbf g_t$ is known from the supplied tokens. The rank $r=\operatorname{rank}W_{\mathrm{logit}}$ counts the independent value components visible in the logits.

\begin{theorem}[Minimum sufficient value information]
\label{thm:behavior-rank}
For $H\geq1$, set $h=\min(H,b)$ and
\[
 W_h=\bigl[e^{\mathbf q_a^\top\mathbf k_j}\bigr]_{1\leq a\leq J,\ h\leq j\leq b},
\]
with the attention scale absorbed into the queries. The minimum continuous sufficient encoding dimension on an open value-cache domain is
\begin{equation}
 d_H=r\bigl(h-1+\operatorname{rank}W_h\bigr).
 \label{eq:behavior-rank}
\end{equation}
An encoding attaining it stores $W_{\mathrm{logit}}\mathbf v_1,\ldots,W_{\mathrm{logit}}\mathbf v_{h-1}$ and a row basis of the weighted tail sums $\sum_{j=h}^b e^{\mathbf q_a^\top\mathbf k_j}W_{\mathrm{logit}}\mathbf v_j$, expressed in $r$ readout coordinates.
\end{theorem}

The fixed keys and supplied tokens make the attention denominators and new-token contributions known. Removing these contributions reveals weighted sums of the surviving cached values. Comparing successive suffix sums exposes the first $h-1$ projected values separately; the remaining values appear only through the independent weighted sums counted by $\operatorname{rank}W_h$. Each row of $W_h$ describes one query's weights on the tail, so its rank counts independent views of those values. For uniform attention this rank is one and $d_H=rh$: one step needs only the projected total; each additional step exposes one more projected value, until all $b$ projected values are recoverable. With three scalar values and an identity readout, sufficient states for horizons one, two, and three are $(v_1+v_2+v_3)$, $(v_1,v_2+v_3)$, and $(v_1,v_2,v_3)$, respectively. The extra stored value at each longer horizon lets the decoder subtract the next expired value from the remaining total. More varied query weights can reveal several independent sums in a single step. \Cref{app:behavior-rank} proves sufficiency and minimality.

\paragraph{What future outputs reveal across layers.}
In a decoder stack, the caches all arise from the same prompt, so their independent degrees of freedom cannot simply be added. Instead, we ask which prompt inputs future logits reveal. For local radii $\rho_\ell$, write $\Delta=\sum_{\ell=1}^L\rho_\ell$ and $s=\min(n,\Delta)$. Information can travel from an input to an output $\Delta$ positions later along the dependency chain through each window's oldest position. Reconstruction is possible if each layer's output uniquely determines that oldest input when newer inputs are fixed---that is, the map is \emph{injective in its oldest input}.

\begin{theorem}[A continuation identifies the prompt suffix]
\label{thm:behavior-stack}
Consider a purely local width-$d$ stack with continuous layer and native-cache maps, minimal rolling caches, and fixed positions and metadata. Suppose every full-window map is injective in its oldest input, and radius-zero maps and the final logit readout are injective. If $H\geq\Delta$ steps are legal, the logit trace of any fixed length-$\Delta$ token sequence identifies the last $s$ prompt input rows. The minimum continuous sufficient encoding dimension on an open suffix domain is $sd$.
\end{theorem}

For example, take two layers with two-token windows, so $\Delta=2$, and a prompt of at least two tokens. The final prompt row reaches the second future output through layer-1 position $n+1$ and layer-2 position $n+2$. The other inputs along this path come from the two known appended tokens. Injectivity therefore lets this output identify that prompt row. The first future output then identifies the second-to-last row, since all newer inputs are now known. The general proof repeats this backward reconstruction through the suffix. \Cref{app:behavior-stack} handles the prompt-start boundary and proves the dimension bound. \Cref{app:behavior-attention} constructs a normalized nonlinear decoder satisfying these assumptions and extends them to an open set of content-dependent decoders, with an injective logit readout, an invertible combined value--output map on the full hidden space, and sufficiently small query/key and FFN output weights.

\paragraph{Adding the requested prompt logits.}
Future outputs identify the suffix needed for continuation, but prefill also returns the current prompt logits. Their dependencies extend one position farther back than those of the first future output. Once the newer suffix is known, the same injectivity argument identifies this additional row whenever it lies within the prompt.

\begin{corollary}[Information in prompt logits and future outputs]
\label{cor:behavior-boundary}
Under \cref{thm:behavior-stack}, the prompt-boundary logits and future outputs together identify exactly the last $\min(n,\Delta+1)$ input rows. Their minimum continuous sufficient representation dimension on an open input domain is $d\min(n,\Delta+1)$.
\end{corollary}

For the two-layer example, the future outputs identify the last two prompt rows; adding the prompt logits identifies a third when $n\geq3$. These are exactly the $q_0=\min(n,1+\Delta)$ input rows of the cone in \cref{eq:suffix}. Under these conditions, \textbf{the cone also defines an information boundary}: re-encoding may change how this information is stored, but cannot remove it. The continuation state alone requires the $sd$ coordinates of \cref{thm:behavior-stack}; the additional row, when present, is identified through the returned prompt logits.
\endgroup

\subsection{Fixed Keys: Exact Rank and Distinguishing Continuations}
\label[appendix]{app:behavior-rank}

\paragraph{Model and known contributions.}
Consider one causal softmax-attention layer with window $b+1$ including the current row and an initially full cache of $b\geq1$ rows. The initial keys $\mathbf k_1,\ldots,\mathbf k_b\in\mathbb R^{d_k}$ are fixed and known, and only the values $\mathbf v_j\in\mathbb R^{d_v}$ vary. Rows are indexed oldest first. A token has a cache-independent, position-independent query in $\{\mathbf q_1,\ldots,\mathbf q_J\}$, and every query is realized by a legal token at every step. Every token sequence through the horizon $H$ is legal. Appended keys and values are known functions of the supplied token and position. The logits are
\begin{equation}
 \mathbf z_t=\mathbf g_t(u)+W_{\mathrm{logit}} \mathbf o_t,\qquad W_{\mathrm{logit}}:\mathbb R^{d_v}\to\mathbb R^{\nvoc},\qquad \operatorname{rank}W_{\mathrm{logit}}=r,
 \label{bapp:eq:readout}
\end{equation}
where $\mathbf o_t$ is the attention output and $\mathbf g_t(u)$ is known from the continuation. Attention's usual scale is absorbed into $\mathbf q_a$.

At step $t\leq b$, the surviving initial rows are exactly $t,\ldots,b$. For a given continuation ending in query $\mathbf q_a$, let $D_{t,a}>0$ be the softmax denominator and $\mathbf c_{t,a}$ the projected numerator contribution of appended tokens. Both are known independently of the initial values. Therefore
\begin{equation}
 D_{t,a}(\mathbf z_t-\mathbf g_t)-\mathbf c_{t,a}
 =\mathbf y_{t,a}:=\sum_{j=t}^{b}e^{\mathbf q_a^\top \mathbf k_j}W_{\mathrm{logit}}\mathbf v_j.
 \label{bapp:eq:fixed-observation}
\end{equation}
Different prefixes may have different known denominators, which does not affect the recovery of $\mathbf y_{t,a}$. Every pair $(t,a)$ is realized by a fixed legal prefix of length $t-1$ followed by a query-$\mathbf q_a$ token. At $t>b$, no initial value remains.

\begin{proof}[Proof of \cref{thm:behavior-rank}]
Let $h=\min(H,b)$, $w_{aj}=e^{\mathbf q_a^\top \mathbf k_j}$, and define
\[
 \Phi_{(t,a),j}=\mathrm{1}\{j\geq t\}w_{aj},\qquad
 W_h=[w_{aj}]_{1\leq a\leq J,\ h\leq j\leq b}.
\]
\cref{bapp:eq:fixed-observation} shows that $H$-equivalence is exactly equality of the linear observations with coefficient rows $\Phi$. For $t<h$,
\[
 \Phi_{(t,a),\cdot}-\Phi_{(t+1,a),\cdot}=w_{at}\mathbf e_t^\top.
\]
Since $w_{at}>0$, the first $h-1$ coordinate rows belong to the row space. Removing those coordinates leaves precisely the row space of $W_h$, supported on columns $h,\ldots,b$. The supports are disjoint, so
\begin{equation}
 \operatorname{rank}\Phi=h-1+\operatorname{rank}W_h,
 \qquad d_H=r\bigl(h-1+\operatorname{rank}W_h\bigr).
 \label{bapp:eq:value-rank}
\end{equation}
The full observation matrix is $\Phi\otimes W_{\mathrm{logit}}$, up to coordinate ordering, and therefore has rank $d_H$. A row-space basis gives a sufficient linear encoding in $d_H$ real coordinates.

For necessity, intersect the open value-cache domain with a small affine slice complementary to the observation kernel. This slice has dimension $d_H$, and the observation map is injective on it. Any sufficient encoder must also be injective on this slice. A continuous injection from an open subset of $\mathbb R^{d_H}$ into $\mathbb R^m$, $m<d_H$, is impossible: composing it with the coordinate inclusion into $\mathbb R^{d_H}$ contradicts invariance of domain, since the image would be open and contained in a proper linear subspace. Only continuity of the encoder enters this dimension argument.

\end{proof}

\paragraph{A closed form for exponentially weighted queries.}
Suppose $\mathbf q_a=\tau_a\boldsymbol\xi$ with distinct real $\tau_a$, and the projected keys $\lambda_j=\boldsymbol\xi^\top \mathbf k_j$ are distinct. A nonzero sum of $N$ exponentials $\sum_{j=1}^N c_j e^{\lambda_j\tau}$ has at most $N-1$ distinct real zeros. To prove this, discard zero coefficients, divide by the exponential with smallest exponent, and differentiate. Rolle's theorem and induction apply to the remaining at most $N-1$ terms, with a nonzero constant as the base case. Thus every square submatrix of $[e^{\tau_a\lambda_j}]$ with distinct rows and columns is nonsingular. Consequently
\[
 \operatorname{rank}W_h=\min(J,b-h+1),\qquad
 d_H=r\min\{b,H+J-1\}.
\]
\cref{bapp:eq:value-rank} itself holds without the distinctness condition.

\paragraph{An optimal encoding and continuations that recover it.}
Set $\bar{\mathbf v}_j=W_{\mathrm{logit}}\mathbf v_j$, express each vector in $r$ coordinates on $\operatorname{im}W_{\mathrm{logit}}$, and let $I_h$ index a row basis of $W_h$. An optimal sufficient encoding is
\begin{equation}
 E_H(\mathbf v_1,\ldots,\mathbf v_b)=\left(\bar{\mathbf v}_1,\ldots,\bar{\mathbf v}_{h-1},(\mathbf s_a)_{a\in I_h}\right),
 \qquad \mathbf s_a=\sum_{j=h}^b w_{aj}\bar{\mathbf v}_j.
 \label{bapp:eq:value-quotient}
\end{equation}
All other $\mathbf s_a$ follow by known linear combinations. At most $J$ token sequences of length $h$ identify it: choose a token $a_0$ and use $a_0^{h-1}a$ for each query-realizing token $a$. Last-step outputs recover the tail sums. The shared-prefix outputs together with the final output for $a_0$ give $\mathbf y_{t,a_0}$ for $t=1,\ldots,h$, and adjacent differences recover the individual $\bar{\mathbf v}_t$. In fact, $\operatorname{rank}W_h$ sequences suffice: choose $a_0$ from a tail row basis and use only that basis's final tokens. When $h=1$, this is simply a row-basis measurement. Each sequence is a separate continuation from the same initial state.

\paragraph{Uniform attention.}
If every query is zero, \cref{bapp:eq:value-quotient} becomes
\begin{equation}
 \left(W_{\mathrm{logit}}\mathbf v_1,\ldots,W_{\mathrm{logit}}\mathbf v_{h-1},W_{\mathrm{logit}}\sum_{j=h}^b \mathbf v_j\right),
 \qquad d_H=r\min(H,b).
 \label{bapp:eq:uniform-quotient}
\end{equation}
For $H<b$, adding a vector to $\mathbf v_h$ and subtracting it from $\mathbf v_{h+1}$ preserves all required observations. Attention reads both rows, so their redundancy lies in the continuation behavior and not in the absence of a graph path.

\subsection{Local Stacks: Forgetting and Input Reconstruction}
\label[appendix]{app:behavior-stack}

Consider a fixed-width local stack
\begin{equation}
 \mathbf h_{0,t}=\mathbf x_t,\qquad
 \mathbf h_{\ell,t}=F_{\ell,t}(\mathbf h_{\ell-1,t-\rho_\ell},\ldots,\mathbf h_{\ell-1,t}),
 \qquad \mathbf z_t=G_t(\mathbf h_{L,t}).
 \label{bapp:eq:stack}
\end{equation}
The actual causal mask applies at the prompt start. Position dependence is allowed, but supports and metadata are fixed, and the stack has no global layer or other recurrent state. For continuous-state claims, layer maps and the native-cache construction are continuous. A full-window map is \emph{injective in its oldest input} when fixing all newer inputs leaves an injective function of the first argument. Radius-zero maps must be injective in their sole argument. The condition is needed only for full windows, because the reconstruction below never passes through a window truncated by the prompt start.

\begin{lemma}[Finite forgetting and suffix sufficiency]
\label{bapp:lem:forgetting}
With minimal rolling caches retaining at most $\rho_\ell$ previous rows, two initialized states with the same metadata and appended tokens have identical caches through layer $\ell$ after step $t\geq\Delta_\ell$. Their layer-$\ell$ outputs agree for $t>\Delta_\ell$. Thus equivalence through a legal horizon $H$ is determined by continuations of length at most $\min(H,\Delta)$. For reachable states from a length-$n$ prompt, both the initial cache and future outputs depend only on the last $s=\min(n,\Delta)$ input rows.
\end{lemma}
\begin{proof}
Layer-0 rows are fixed by the supplied tokens. Layer 1 has expired its original cache after $\rho_1$ steps. Inductively, at $t\geq\Delta_\ell$ the newly installed layer-$\ell$ rows originate at lower-layer positions
\[
 t-\rho_\ell+1,\ldots,t,
\]
all strictly greater than $\Delta_{\ell-1}$, so they agree. For the current output, the oldest read position is $t-\rho_\ell$, which exceeds $\Delta_{\ell-1}$ when $t>\Delta_\ell$. Radius-zero caches are empty and their rowwise maps preserve equality. After step $\Delta$, the complete states coincide, and later outputs add no distinction. Output $\Delta$ can still differ even though the post-step caches agree.

For reachable states, layer-$\ell$ cache rows at the prompt boundary originate at positions $n-\rho_\ell+1,\ldots,n$. Their earliest input ancestor is $n-\Delta_\ell+1\geq n-\Delta+1$. A future output's earliest prompt ancestor is also no earlier than $n+1-\Delta$. Intersecting with the sequence domain gives exactly the stated sufficient suffix. Recomputation uses the original absolute positions.
\end{proof}

\begin{lemma}[The maximal-delay path]
\label{bapp:lem:path}
If every full-window map in \cref{bapp:eq:stack} is injective in its oldest input, then $\mathbf h_{\ell,t}$ is injective in $\mathbf x_{t-\Delta_\ell}$ with all newer inputs fixed, whenever that interval lies inside the sequence. If the oldest-input derivatives are square and nonsingular, the composite derivative is nonsingular.
\end{lemma}
\begin{proof}
Only the oldest layer-$(\ell-1)$ argument, at position $t-\rho_\ell$, can depend on $\mathbf x_{t-\Delta_\ell}$. All other arguments have strictly later earliest ancestors. By induction that oldest argument is injective in the input of interest, and composition with $F_{\ell,t}$ proves the claim. The derivative is the product along this unique maximal-delay path. Every window on the path lies inside the sequence because its earliest input does, and zero-radius maps compose at the same position.
\end{proof}

\begin{proof}[Proof of \cref{thm:behavior-stack}]
If $\Delta=0$, the rolling state is empty and the theorem is immediate. Assume $\Delta>0$, the local oldest-input condition, and an injective final readout. \cref{app:behavior-attention} gives normalized-attention conditions that imply these hypotheses. Fix any one legal token sequence of length $\Delta$. Index the relevant prompt suffix as $\mathbf x^{(1)},\ldots,\mathbf x^{(s)}$, oldest first. Row $\mathbf x^{(j)}$ occurs at position $n-s+j$. Its output $\Delta$ positions later is observed at continuation time
\begin{equation}
 t_j=\Delta-s+j\in\{1,\ldots,\Delta\}.
 \label{bapp:eq:reconstruction-times}
\end{equation}
This output depends on that row and newer inputs, and on no earlier row. At $j=s$, all newer inputs are the fixed continuation. \cref{bapp:lem:path} and the injective readout recover $\mathbf x^{(s)}$. Successively using $j=s-1,\ldots,1$ recovers every suffix row. This remains valid when $n<\Delta$: the selected output's earliest input is $n-s+j\geq1$, so every window on its maximal-delay path is full. Equivalently, the most recent differing suffix row distinguishes two prompts at its selected time. Equal suffixes give equal future traces by \cref{bapp:lem:forgetting}.

On an open continuous suffix domain, every sufficient continuous initial encoder, composed with the continuous reachable-cache map, must be injective on $sd$ dimensions. Invariance of domain gives the lower bound $sd$, and storing the suffix during prefill and recomputing gives the upper bound.
\end{proof}

\paragraph{Discrete token states.}
Under the same hypotheses, for $N_{\mathrm{emb}}$ distinct token embeddings with all relevant prompt and continuation sequences legal, there are exactly $N_{\mathrm{emb}}^s$ distinguishable reachable suffixes. The necessary and attainable fixed-width initial bit count is therefore $\lceil s\log_2N_{\mathrm{emb}}\rceil$. Here $N_{\mathrm{emb}}$ counts distinct embeddings, which need not equal the vocabulary size.

\begin{proof}[Proof of \cref{cor:behavior-boundary}]
Include the requested prompt-boundary logits $\mathbf z_n$ together with the future trace of the fixed length-$\Delta$ sequence. Let $s_+=\min(n,\Delta+1)$. If $n\leq\Delta$, \cref{thm:behavior-stack} already identifies every prompt row, so the joint observation identifies its last $s_+=n$ rows. If $n>\Delta$, the future trace identifies $\mathbf x_{n-\Delta+1},\ldots,\mathbf x_n$. With those newer rows fixed, the boundary output $\mathbf z_n$ is injective in $\mathbf x_{n-\Delta}$ by \cref{bapp:lem:path} and injectivity of its readout. Its full input interval starts at $n-\Delta\geq1$, so the lemma applies. This recovers precisely one additional row. Conversely, the boundary logits depend only on $\mathbf x_{n-\Delta},\ldots,\mathbf x_n$, and the continuation state only on the newer $\Delta$ rows, so equality of the last $s_+$ rows gives equal joint observations. When $\Delta=0$, the injective rowwise stack and boundary readout identify the final prompt row directly.

For the continuous dimension claim, fix all prompt coordinates before these last $s_+$ rows and take a sufficiently small open affine slice varying the $s_+d$ remaining coordinates inside the declared open input domain. The joint observation is injective on that slice. Any continuous representation sufficient to reproduce both the boundary output and future traces must therefore also be injective there. Invariance of domain gives the lower bound $s_+d$. Storing the last $s_+$ input vectors and recomputing both responses supplies a continuous representation of that dimension, proving equality.

The joint response thus distinguishes exactly the last $\min(n,\Delta+1)$ input rows and has minimum continuous representation dimension $d\min(n,\Delta+1)$, in agreement with the input support of the cache-complete cone. The additional row is carried by the returned prompt logits, so the continuation state alone keeps the $sd$ coordinates of \cref{thm:behavior-stack}.
\end{proof}

\subsection{Verifiable Conditions for Normalized Attention}
\label[appendix]{app:behavior-attention}

\paragraph{Positive-epsilon RMSNorm.}
For $\epsilon>0$, define the unit-gain map
\begin{equation}
 \mathcal N_\epsilon(\mathbf x)=\frac{\mathbf x}{\sqrt{\epsilon+\|\mathbf x\|^2/d}}.
 \label{bapp:eq:rms}
\end{equation}
It is a smooth bijection from $\mathbb R^d$ onto the open ball of radius $\sqrt d$. If $\mathbf r=\mathcal N_\epsilon(\mathbf x)$, its inverse is
\begin{equation}
 \mathbf x=\frac{\sqrt\epsilon\,\mathbf r}{\sqrt{1-\|\mathbf r\|^2/d}}.
 \label{bapp:eq:rms-inverse}
\end{equation}
Writing $a=(\epsilon+\|\mathbf x\|^2/d)^{1/2}$ gives
\[
 D\mathcal N_\epsilon(\mathbf x)=a^{-1}I-\frac{\mathbf x\mathbf x^\top}{d a^3}.
\]
The tangential eigenvalues are $a^{-1}$ and the radial eigenvalue is $\epsilon/a^3$, all positive. An invertible diagonal gain preserves injectivity and nonsingularity.

\paragraph{A nonlinear decoder satisfying the assumptions.}
Set the query and key projections to zero, turn off the FFN output, and choose a combined value--output map on the full hidden space $\alpha_\ell I$ with $\alpha_\ell>0$. Every full-window block becomes
\begin{equation}
 \mathbf h_{\ell,t}=\mathbf h_{\ell-1,t}
 +\frac{\alpha_\ell}{\rho_\ell+1}
 \sum_{j=0}^{\rho_\ell}\mathcal N_{\epsilon_\ell}(\mathbf h_{\ell-1,t-j}).
 \label{bapp:eq:uniform-witness}
\end{equation}
Fixed RoPE acts on zero query and key vectors and has no effect. For $\rho_\ell>0$, holding newer rows fixed leaves a constant plus a nonzero multiple of the injective normalized oldest row. For $\rho_\ell=0$, the map is $\mathbf x+\alpha_\ell\mathcal N_{\epsilon_\ell}(\mathbf x)$. Its Jacobian is positive definite, and integration along a line segment shows strict monotonicity and therefore global injectivity. All oldest-input derivatives are nonsingular. A final positive-epsilon RMSNorm followed by a full-column-rank logit readout is injective. A tied logit readout is compatible when the vocabulary has at least $d$ tokens, by choosing its embedding matrix to have column rank $d$.

This is an explicit nonlinear residual decoder that satisfies \cref{thm:behavior-stack}, and standard multihead attention spanning the full hidden width realizes $\alpha I$ by partitioning value coordinates among heads. The following conditions also admit nonzero, content-dependent attention and nonzero FFNs.

\begin{lemma}[One varying normalized softmax row]
\label{bapp:lem:radial}
Let $\mathbf r$ vary in a convex open set containing $\mathbf b_0$, and let $D_0>0$ and $\mathbf a_0$ be fixed. Define
\[
 f(\mathbf r)=\mathbf b_0+\alpha(\mathbf r)(\mathbf r-\mathbf b_0),\qquad
 \alpha(\mathbf r)=\frac{e^{\mathbf a_0^\top \mathbf r}}{D_0+e^{\mathbf a_0^\top \mathbf r}}.
\]
If $1+(1-\alpha(\mathbf r))\mathbf a_0^\top(\mathbf r-\mathbf b_0)>0$ throughout the domain, $f$ is globally injective and its derivative is nonsingular. On an open radius-$R_0$ ball, the condition $2R_0\|\mathbf a_0\|\leq1$ is sufficient.
\end{lemma}
\begin{proof}
Since $\alpha>0$, $\mathbf b_0$ is the unique input mapped to $\mathbf b_0$. Any other equal outputs require input displacements on the same positive ray from $\mathbf b_0$. On a ray $\mathbf r=\mathbf b_0+t\mathbf v$, the output displacement length is proportional to $t\alpha(\mathbf b_0+t\mathbf v)$, whose derivative is
\[
 \alpha(\mathbf r)\bigl[1+(1-\alpha(\mathbf r))\mathbf a_0^\top(\mathbf r-\mathbf b_0)\bigr]>0.
\]
The ray segment between candidates stays in the convex domain, proving injectivity. Direct differentiation and the matrix determinant lemma give
\begin{align}
 Df(\mathbf r)&=\alpha(\mathbf r)\bigl[I+(1-\alpha(\mathbf r))(\mathbf r-\mathbf b_0)\mathbf a_0^\top\bigr],\nonumber\\
 \det Df(\mathbf r)&=\alpha(\mathbf r)^d\bigl[1+(1-\alpha(\mathbf r))\mathbf a_0^\top(\mathbf r-\mathbf b_0)\bigr]>0.
 \label{bapp:eq:radial-derivative}
\end{align}
For the ball, $\mathbf a_0^\top(\mathbf r-\mathbf b_0)\geq-2R_0\|\mathbf a_0\|\geq-1$, which implies the required strict positivity.
\end{proof}

\paragraph{Single-head content dependence.}
Consider a bias-free local head with $\rho\geq1$, hidden width $d$, key width $d_k$, and an invertible combined value/output map. Normalize every row by $\Gamma\mathcal N_\epsilon$, with positive epsilon and invertible diagonal gain. Write $\mathbf r_i=\mathcal N_\epsilon(\mathbf x_i)$, $\widetilde W_{\mathrm Q}=W_{\mathrm Q}\Gamma$, $\widetilde W_{\mathrm K}=W_{\mathrm K}\Gamma$, and $A=W_{\mathrm O}W_{\mathrm V}\Gamma$. The query and key vectors use fixed orthogonal positional rotations, and scores are dot products divided by $\sqrt{d_k}$. With the oldest row varying and all newer rows fixed, the current query $\mathbf q$ is fixed. If the oldest key rotation is $S_{\rm old}$, put
\[
 \mathbf a_0=\widetilde W_{\mathrm K}^\top S_{\rm old}^\top \mathbf q/\sqrt{d_k},\qquad
 D_0=\sum_{i\in\mathrm{newer}}e^{\mathbf q^\top \mathbf k_i/\sqrt{d_k}},\qquad
 \mathbf b_0=D_0^{-1}\sum_{i\in\mathrm{newer}}e^{\mathbf q^\top \mathbf k_i/\sqrt{d_k}}\mathbf r_i.
\]
The current row is among the newer rows, so $D_0>0$, and their convex mean $\mathbf b_0$ lies inside the radius-$\sqrt d$ ball. The attention output is exactly $Af(\mathbf r)$, with $f$ from \cref{bapp:lem:radial}. Orthogonality gives
\[
 \|\mathbf a_0\|\leq
 \frac{\sqrt d\,\|W_{\mathrm K}\Gamma\|\|W_{\mathrm Q}\Gamma\|}{\sqrt{d_k}}.
\]
Consequently a sufficient uniform condition is
\begin{equation}
 \frac{2d\,\|W_{\mathrm K}\Gamma\|\|W_{\mathrm Q}\Gamma\|}{\sqrt{d_k}}<1,
 \qquad A\text{ invertible}.
 \label{bapp:eq:single-condition}
\end{equation}
It implies oldest-input injectivity and a nonsingular derivative after composing with RMSNorm and $A$. The current-row residual is fixed, so adding it changes neither conclusion. The non-strict inequality also suffices for injectivity, and the strict inequality defines an open parameter set. With identity positional rotations, the sharper condition $2d\|\widetilde W_{\mathrm K}^\top\widetilde W_{\mathrm Q}\|/\sqrt{d_k}\leq1$ suffices.

\paragraph{A nonzero normalized gated-SiLU residual.}
As in invertible residual self-attention \citep{kim2021}, a row map $T(\mathbf x)=\mathbf x+g(\mathbf x)$ is injective whenever $g$ has global Lipschitz constant $\kappa<1$, because
\[
 \|T(\mathbf x)-T(\mathbf y)\|\geq(1-\kappa)\|\mathbf x-\mathbf y\|.
\]
If $g$ is differentiable, $I+Dg$ is nonsingular as well. For the bias-free branch
\[
 g(\mathbf x)=W_2[\operatorname{SiLU}(W_1\mathbf r)\odot W_3\mathbf r],\qquad
 \mathbf r=\Gamma_f\mathcal N_{\epsilon_f}(\mathbf x),\qquad R_f=\sqrt d\|\Gamma_f\|,
\]
a valid global bound is
\begin{equation}
 \operatorname{Lip}(g)\leq
 \frac{\|\Gamma_f\|}{\sqrt{\epsilon_f}}
 \|W_2\|\|W_1\|\|W_3\|R_f
 \left(2+\frac{\|W_1\|R_f}{4}\right).
 \label{bapp:eq:mlp-condition}
\end{equation}
Indeed, $\|\mathbf r\|<R_f$, $\|D\mathbf r\|\leq\|\Gamma_f\|/\sqrt{\epsilon_f}$, $|\operatorname{SiLU}(u)|\leq|u|$, and $|\operatorname{SiLU}'(u)|\leq1+|u|/4$. Differentiating the Hadamard product, its first term is bounded by $\|W_3\|R_f(1+\|W_1\|R_f/4)\|W_1\|$ and its second by $\|W_1\|R_f\|W_3\|$, and multiplication by $W_2$ and $D\mathbf r$ proves the displayed bound. A sufficiently small nonzero $W_2$ makes the bound less than one, and the attention and FFN gains and epsilons are separate parameters.

\begin{proposition}[A criterion for multihead attention]
\label{bapp:prop:mha}
At a positive-radius layer, suppose all heads share the same pre-attention RMSNorm and the same full visible window of $w$ rows. The query and key projections are bias-free, the scores of head $h$ are dot products divided by $\sqrt{d_{k,h}}$, and fixed head-specific orthogonal RoPE is permitted. Let
\[
 C_h=W_{\mathrm O,h}W_{\mathrm V,h}\Gamma,\qquad A=\sum_h C_h,\qquad
 \beta_h=\frac{d\|W_{\mathrm K,h}\Gamma\|\|W_{\mathrm Q,h}\Gamma\|}{\sqrt{d_{k,h}}}.
\]
Assume $A$ is invertible and
\begin{equation}
 \eta=\sum_h\|A^{-1}C_h\|
 \left[e^{2\beta_h}(1+2\beta_h)-1\right]<1.
 \label{bapp:eq:mha-condition}
\end{equation}
Then the attention output $\mathbf o$ is globally injective in its oldest normalized input with newer rows fixed, its derivative is nonsingular, and
\begin{equation}
 \|\mathbf o(\mathbf r)-\mathbf o(\mathbf r')\|
 \geq\frac{\sigma_{\min}(A)(1-\eta)}{w}\|\mathbf r-\mathbf r'\|.
 \label{bapp:eq:mha-separation}
\end{equation}
\end{proposition}
\begin{proof}
Each head has normalized mean $f_h(\mathbf r)=\mathbf b_h+\alpha_h(\mathbf r)(\mathbf r-\mathbf b_h)$, hence
\[
 Df_h=\alpha_h[I+(1-\alpha_h)(\mathbf r-\mathbf b_h)\mathbf a_h^\top].
\]
Its scores have magnitude at most $\beta_h$, so $e^{-2\beta_h}\leq w\alpha_h\leq e^{2\beta_h}$ and $\|(\mathbf r-\mathbf b_h)\mathbf a_h^\top\|\leq2\beta_h$. Therefore
\[
 \|wDf_h-I\|
 \leq e^{2\beta_h}-1+2\beta_h e^{2\beta_h}.
\]
Since $\mathbf o=\sum_h C_hf_h$ and $\sum_h A^{-1}C_h=I$,
\[
 \left\|D[wA^{-1}\mathbf o]-I\right\|\leq\eta.
\]
Integrate this derivative perturbation along a segment in the convex normalized-input ball:
\[
 \|wA^{-1}(\mathbf o(\mathbf r)-\mathbf o(\mathbf r'))-(\mathbf r-\mathbf r')\|
 \leq\eta\|\mathbf r-\mathbf r'\|.
\]
The reverse triangle inequality and multiplication by $A/w$ give \cref{bapp:eq:mha-separation}. After invertible scaling, the derivative differs from the identity by a matrix of norm less than one, so it is nonsingular. Invertibility is required of the combined map $A=\sum_h C_h$; individual head maps may have lower rank and differ across heads.
\end{proof}

Composing either attention criterion with the injective pre-normalization, the fixed current residual, and a residual FFN whose bound in \cref{bapp:eq:mlp-condition} is below one verifies the hypotheses of \cref{thm:behavior-stack} on the full-window maps of the maximal-delay paths. Radius-zero layers must in addition be injective row maps, as in the construction above. Standard multihead attention spanning the full hidden width can make $A$ invertible, and for such value and output weights, sufficiently small nonzero query/key and FFN output matrices give an open parameter region that satisfies the strict bounds.

\section{Extended Related Work}
\label[appendix]{app:related}

We expand the comparisons of \cref{sec:related} in three groups: methods that select or reuse work, systems and kernels that execute the retained work, and theory that constrains the information needed for exact outputs.

\paragraph{Local and sparse attention architectures.}
Sparse Transformers factorize attention into sparse patterns \citep{child2019sparse}, Longformer combines local and global attention \citep{beltagy2020longformer}, Big Bird also includes random connections \citep{zaheer2020bigbird}, and graph transformers can restrict attention to local neighborhoods of a graph \citep{yan2025classifying}. Mistral-7B, Gemma~2, and Gemma~3 bring sliding-window or interleaved local and global attention to pretrained decoders \citep{jiang2023mistral,gemmateam2024gemma2,gemmateam2025gemma3}. When such a pattern is causal and fixes the reads of every row in advance, \cref{eq:recurrence} applies with the pattern's supports, and each global layer requires computation at all prompt positions in every lower layer (\cref{app:global}). Multi-query and grouped-query attention share key/value heads across queries \citep{shazeer2019mqa,ainslie2023gqa}. They shrink the cache but leave unchanged the positions that each query reads.

\paragraph{Cache compression and selection.}
H2O, SnapKV, and StreamingLLM select or retain subsets of cached context \citep{zhang2023h2o,li2024snapkv,xiao2024streamingllm}, and Quest keeps the full KV cache but selects the pages to read using the current query \citep{tang2024quest}. These methods change what later decoding stores or reads, so they do not guarantee the outputs of dense execution. \method{} keeps the continuation state intact and removes only prefill work on which no requested output or state entry depends, so a compression policy can also be applied to the state that \method{} produces.

\paragraph{Cache reuse and serving systems.}
PagedAttention manages KV memory \citep{kwon2023vllm}. SGLang reuses shared prefixes, Prompt Cache reuses schema-defined prompt modules, and CacheBlend selectively recomputes cached chunks to fuse them \citep{zheng2024sglang,gim2024promptcache,yao2024cacheblend}. Marconi manages prefix caching for hybrid attention and recurrent models \citep{pan2025marconi}. KV-Runahead parallelizes prompt processing, Sarathi-Serve schedules chunked prefills, and DistServe separates prefill from decoding \citep{cho2024kvrunahead,agrawal2024sarathi,zhong2024distserve}. PrefillOnly specializes execution for workloads that need a single output \citep{prefillonly2025}. These systems organize memory, reuse, and scheduling across requests and devices, while \method{} reduces the work of a single prefill.

\paragraph{Attention kernels.}
FlashAttention uses IO-aware tiling \citep{dao2022flashattention}, FlashAttention-2 improves work partitioning \citep{dao2024flashattention2}, and FlashAttention-3 exploits asynchronous execution on Hopper GPUs and also provides a low-precision option \citep{shah2024flashattention3}. FlashMask skips statically masked blocks \citep{wang2025flashmask}, and FlashInfer provides flexible attention and cache execution \citep{ye2025flashinfer}. These kernels determine how efficiently a given set of rows is executed, whereas \method{} determines which rows are executed at all.

\paragraph{Training-time selection and compression.}
Token selection and activation compression also reduce the cost of training. TokenTune approximates gradient computation through selected tokens during fine-tuning \citep{simoulin2024tokentune}, and PAMM stores compressed input activations and approximates the weight gradients \citep{khalaf2026pamm}. Both approximate a training computation, whereas \method{} applies to inference with fixed weights and removes only computation that cannot affect the requested outputs or the continuation state.

\paragraph{Evaluating efficiency.}
Green AI argues for treating efficiency as an evaluation criterion alongside accuracy \citep{schwartz2020green}. Measurements of inference energy reinforce the need to evaluate the work performed for each task \citep{luccioni2024power}, and reporting energy and carbon footprints systematically requires explicit accounting boundaries \citep{henderson2020energy}. MLPerf Inference defines workloads, scenarios, and quality targets so that inference measurements are comparable \citep{reddi2020mlperf}. Our measurements report prefill latency, peak allocated memory, and GPU energy under the protocols of \cref{app:protocol}, each with its comparator and measurement boundary.

\paragraph{State information and lower bounds.}
Attention has been analyzed through space lower bounds for streaming computation \citep{haris2025,kochetkova2026}, I/O complexity \citep{saha2024}, parameter identifiability \citep{henry2024}, compositional prefix memories \citep{nowak2026}, and expressivity--efficiency tradeoffs for hybrid sequence models \citep{cooper2026}. In cellular automata, the share of states with a unique preimage measures reversibility \citep{chen2026multi}, and permutivity in the extreme input variables of bipermutive rules lets preimages be computed from boundary values \citep{mariot2014}. \cref{app:behavior} reconstructs the prompt suffix from future outputs along maximal-delay paths under explicit observability conditions. Its single-layer result gives the minimum continuous value-state dimension for fixed known keys, while the multilayer result concerns the input-suffix information distinguished by the outputs.

\begingroup
\section{Further Experiments}
\label[appendix]{app:further}

All experiments of this appendix use A100-SXM4-40GB GPUs, BF16, and each model's original weights. The Mistral-7B experiments (\cref{app:further-vllm} and the natural-text test of \cref{app:further-numerics}) use Mistral-7B-v0.1, inside the vLLM engine where stated. For the hybrid models, dense prefill, FLS, and \method{} run through one executor per model family (PyTorch 2.9.1, transformers 5.22.2). The executor calls the pretrained modules for every projection, normalization, convolution, and feed-forward block, so the three schedules differ only in the rows that each layer computes. A pilot run on each model checks that the dense executor reproduces the native Hugging Face forward bitwise. Prompts are prefixes of public-domain books. Speedups are geometric means over three books of per-book paired ratios, with the schedules timed in randomized order (20 repetitions up to 32K tokens, 10 at 64K, and 6 above; two books for Laguna-XS.2 at 256K). Every timing includes planning. K denotes 1,024 tokens; the 124K and 256K prompts have 126,976 and 262,000 tokens.

\subsection{Current Hybrid Models}
\label[appendix]{app:further-models}

\cref{tab:further-architectures} lists the current hybrid models that we evaluate. In each of them, local mixers follow the last global-attention layer, so the rule of \cref{sec:global} lets \method{} restrict that layer and every layer above it. \cref{tab:further-models} gives every measured prompt length. The LFM2-2.6B rows repeat the experiment of \cref{app:hybrid} with the executor of this appendix and reproduce it ($1.067\times$, $1.073\times$, and $1.081\times$ there). For Gemma-3-4B, \cref{app:hybrid} compares with native Hugging Face SDPA, the fastest baseline of that protocol. With the executor and library versions of this appendix, FLS is the fastest baseline, so \cref{tab:further-models} compares with FLS.

\begin{table}[htbp]
\centering
\caption{\textbf{Current hybrid models.} Sliced layers are the last global layer and the layers above it.}
\label{tab:further-architectures}
\begin{tabular}{@{}>{\raggedright\arraybackslash}p{.2\linewidth}>{\raggedright\arraybackslash}p{.62\linewidth}>{\raggedright\arraybackslash}p{.11\linewidth}@{}}
\toprule
Model & Architecture & Sliced \\
\midrule
LFM2-2.6B \citep{amini2025lfm2} & 30 layers of full attention and width-three causal convolutions; two convolutions follow the last global layer & 3 of 30 \\
LFM2.5-8B-A1B \citep{liquidai2026lfm25} & 24 layers with the same mixers and MoE feed-forward blocks (32 experts, 4 active per token); two convolutions follow the last global layer & 3 of 24 \\
LFM3-1.7B \citep{liquidai2026lfm3} & 24 layers of width-seven convolutions, 256-token sliding-window attention, and global attention; one convolution follows the last global layer & 2 of 24 \\
Laguna-XS.2 \citep{poolside2026laguna} & 40 layers; one global layer followed by three 512-token sliding-window layers, repeated ten times; MoE with 256 experts, 8 active per token, and a shared expert; 33B parameters, run on up to four GPUs & 4 of 40 \\
Gemma-3-4B \citep{gemmateam2025gemma3} & 34 layers; five 1,024-token sliding-window layers per global layer, and four sliding-window layers after the last global layer & 5 of 34 \\
\bottomrule
\end{tabular}
\end{table}

\begin{table}[htbp]
\centering
\caption{\textbf{\method{} on current hybrid models.} Speedups of \method{} over FLS and over dense prefill in the same executor, and the time saved per prompt relative to FLS.}
\label{tab:further-models}
\begin{tabular}{@{}lrrrr@{}}
\toprule
Model & Prompt tokens & Speedup / FLS & Saved / FLS (ms) & Speedup / dense \\
\midrule
LFM2.5-8B-A1B & 8,192 & $1.082\times$ & 15.8 & $1.124\times$ \\
 & 16,384 & $1.092\times$ & 34.1 & $1.134\times$ \\
 & 32,768 & $1.105\times$ & 79.3 & $1.144\times$ \\
 & 65,536 & $1.119\times$ & 207.6 & $1.153\times$ \\
 & 126,976 & $1.136\times$ & 585.9 & $1.163\times$ \\
\addlinespace
LFM2-2.6B & 8,192 & $1.070\times$ & 15.9 & $1.104\times$ \\
 & 16,384 & $1.075\times$ & 35.1 & $1.108\times$ \\
 & 32,768 & $1.081\times$ & 82.2 & $1.112\times$ \\
\addlinespace
LFM3-1.7B & 32,768 & $1.055\times$ & 47.3 & $1.088\times$ \\
 & 65,536 & $1.071\times$ & 140.6 & $1.101\times$ \\
 & 131,072 & $1.094\times$ & 464.4 & $1.120\times$ \\
 & 262,000 & $1.124\times$ & 1,721.4 & $1.142\times$ \\
\addlinespace
Laguna-XS.2 & 8,192 & $1.061\times$ & 63.8 & $1.089\times$ \\
 & 16,384 & $1.067\times$ & 143.2 & $1.094\times$ \\
 & 32,768 & $1.072\times$ & 321.6 & $1.098\times$ \\
 & 65,536 & $1.081\times$ & 787.4 & $1.104\times$ \\
 & 131,072 & $1.088\times$ & 2,132 & $1.106\times$ \\
 & 262,000 & $1.093\times$ & 6,329 & $1.104\times$ \\
\addlinespace
Gemma-3-4B & 8,192 & $1.085\times$ & 41.2 & $1.118\times$ \\
 & 16,384 & $1.107\times$ & 103.1 & $1.140\times$ \\
 & 32,768 & $1.120\times$ & 234.9 & $1.154\times$ \\
 & 65,536 & $1.131\times$ & 536.6 & $1.163\times$ \\
 & 131,072 & $1.143\times$ & 1,289.5 & $1.173\times$ \\
\bottomrule
\end{tabular}
\end{table}

The gain grows with prompt length in every model. Besides the layers above it, \method{} restricts the full-output work of the last global layer to the rows that those layers read, at most a few thousand. The attention part of the skipped work grows quadratically with prompt length, and FLS cannot skip it. Across all 90 timed cases on five models (68 behind \cref{tab:further-models} and 22 behind \cref{tab:further-batched}), the peak allocated memory of \method{} never exceeded that of FLS.

\paragraph{MoE feed-forward blocks.}
In the implementations we evaluate, expert routing is per token, so a skipped row never enters the router and the sliced layers dispatch fewer tokens. On LFM2.5-8B-A1B, \method{} computes 5, 3, and 1 rows in its three sliced MoE layers. Their expert time falls from 11.9, 37.3, and 134.6\,ms under FLS at 8K, 32K, and 124K tokens to 1.9--2.3\,ms, with 0.3--0.4\,ms of routing. At 8K, 16K, and 32K tokens, the MoE model gains $1.082\times$, $1.092\times$, and $1.105\times$, and the non-MoE LFM2-2.6B gains $1.070\times$, $1.075\times$, and $1.081\times$. The MoE model gains more because its three sliced layers are a larger share of its 24 layers than of the 30 layers of LFM2-2.6B.

\subsection{Accuracy of the Closed-Form Count}
\label[appendix]{app:further-prediction}

The MAC count of \cref{eq:mac}, extended with the convolution and expert widths of each model, predicts the speedup of \method{} over FLS from the configuration alone. The measured saving is 92--96\% of the predicted saving on Mistral-7B with FA2, 94--97\% on LFM2-2.6B, 85--94\% on LFM2.5-8B-A1B, 77--86\% on LFM3-1.7B, 84--90\% on Laguna-XS.2, and 91--97\% on Gemma-3-4B. The remainder is time outside the count: normalization, activations, memory traffic, and expert dispatch. Within every model the ordering across prompt lengths is predicted exactly, and over all 25 points the Spearman rank correlation between predicted and measured speedup is 0.975. The saving can therefore be estimated from a configuration before anything is run.

\subsection{Serving Engine}
\label[appendix]{app:further-vllm}

We integrated the schedule into the vLLM engine \citep{kwon2023vllm} and measured BF16 Mistral-7B on one A100 with continuous batching. Prefix caching is enabled, and the prompts do not share a prefix, so every request misses the cache. \cref{tab:further-vllm} gives the throughput of \method{} relative to FLS in the same engine. The median time to first token is 1.7--4.3\% lower at 16K tokens and 5.9--9.7\% lower at 32,512.

\begin{table}[htbp]
\centering
\caption{\textbf{Throughput inside vLLM with continuous batching.} \method{} relative to FLS in the same engine, BF16 Mistral-7B on one A100.}
\label{tab:further-vllm}
\begin{tabular}{@{}lrrrrrr@{}}
\toprule
Concurrency & 1 & 2 & 4 & 8 & 16 & 32 \\
\midrule
16K-token prompts & $1.016\times$ & $1.025\times$ & $1.032\times$ & $1.037\times$ & $1.040\times$ & $1.041\times$ \\
32,512-token prompts & $1.056\times$ & $1.078\times$ & $1.092\times$ & $1.104\times$ & $1.108\times$ & $1.101\times$ \\
\bottomrule
\end{tabular}
\end{table}

\subsection{Chunked and Batched Prefill}
\label[appendix]{app:further-chunked}

Serving engines often prefill long prompts in chunks \citep{agrawal2024sarathi}, and current releases of vLLM and SGLang do so by default. We prefill every prompt in chunks of 2,048 or 8,192 tokens, with the same chunk boundaries for dense prefill, FLS, and \method{}. \method{} plans the cone once for the whole prompt. A chunk that ends before the cone stops after the key/value projection of the last global layer, and only the chunks that overlap the cone run the layers above it. FLS can slice only in the last chunk. \cref{tab:further-chunked} shows that \method{} keeps its one-shot speedup over dense prefill and is $1.135$--$1.171\times$ faster than chunked FLS. Its peak allocated memory was below that of FLS in all 36 cases.

\begin{table}[htbp]
\centering
\caption{\textbf{Chunked prefill.} Speedup of \method{} over FLS and over dense prefill with the same chunks, the one-shot speedup over dense prefill from \cref{tab:further-models}, and the time saved per prompt relative to FLS with the same chunks.}
\label{tab:further-chunked}
\begin{tabular}{@{}lrrrrrr@{}}
\toprule
 & & & \multicolumn{2}{c}{Speedup, same chunks} & One-shot & Saved \\
\cmidrule(lr){4-5}
Model & Prompt tokens & Chunk & / FLS & / dense & / dense & (ms) \\
\midrule
Gemma-3-4B & 32,768 & 2,048 & $1.151\times$ & $1.153\times$ & $1.154\times$ & 292 \\
 & & 8,192 & $1.145\times$ & $1.153\times$ & & 291 \\
 & 65,536 & 2,048 & $1.162\times$ & $1.163\times$ & $1.163\times$ & 678 \\
 & & 8,192 & $1.158\times$ & $1.162\times$ & & 666 \\
 & 131,072 & 2,048 & $1.171\times$ & $1.172\times$ & $1.173\times$ & 1,655 \\
 & & 8,192 & $1.168\times$ & $1.171\times$ & & 1,551 \\
\addlinespace
LFM2.5-8B-A1B & 32,768 & 2,048 & $1.146\times$ & $1.147\times$ & $1.144\times$ & 170 \\
 & & 8,192 & $1.135\times$ & $1.144\times$ & & 117 \\
 & 65,536 & 2,048 & $1.153\times$ & $1.153\times$ & $1.153\times$ & 403 \\
 & & 8,192 & $1.148\times$ & $1.152\times$ & & 296 \\
 & 126,976 & 2,048 & $1.158\times$ & $1.158\times$ & $1.163\times$ & 957 \\
 & & 8,192 & $1.161\times$ & $1.161\times$ & & 771 \\
\bottomrule
\end{tabular}
\end{table}

\cref{tab:further-batched} prefills $B$ prompts from different books in one call. The gain holds under batching, and for the MoE model it grows with the batch size.

\begin{table}[htbp]
\centering
\caption{\textbf{Batched prefill.} Speedup of \method{} over FLS when $B$ prompts are prefilled in one call.}
\label{tab:further-batched}
\begin{tabular}{@{}lrrrrr@{}}
\toprule
Model & Prompt tokens & $B=1$ & $B=2$ & $B=4$ & $B=8$ \\
\midrule
LFM2.5-8B-A1B & 8,192 & $1.080\times$ & $1.087\times$ & $1.090\times$ & $1.092\times$ \\
 & 16,384 & $1.093\times$ & $1.096\times$ & $1.099\times$ & $1.099\times$ \\
 & 32,768 & $1.105\times$ & $1.106\times$ & $1.107\times$ & -- \\
\addlinespace
LFM2-2.6B & 8,192 & $1.069\times$ & $1.072\times$ & $1.072\times$ & $1.072\times$ \\
 & 16,384 & $1.075\times$ & $1.076\times$ & $1.076\times$ & $1.076\times$ \\
 & 32,768 & $1.082\times$ & $1.081\times$ & $1.081\times$ & -- \\
\bottomrule
\end{tabular}
\end{table}

\subsection{Pipeline and Tensor Parallelism}
\label[appendix]{app:further-parallel}

The schedule is fixed before execution by the prompt length and the configuration, and every layer processes contiguous suffixes of positions. It therefore adds no collective operation and never enlarges a payload.

\paragraph{Pipeline parallelism.}
We split the layers into two stages on two A100s. The single-request time to first token is the sum of the stage times and keeps the full saving under any split. Because \method{} lightens the top layers, saturated throughput uses a static cost-balanced split, which places the stage boundary one layer earlier than the equal-layer split and is computed once offline. Pipeline logits are bitwise equal to single-GPU logits. \cref{tab:further-parallel} gives both metrics.

\paragraph{Tensor parallelism.}
A two-way tensor-parallel executor splits attention heads, convolution channels, and feed-forward or per-expert widths across two GPUs, with two all-reduces per layer. \method{} slices positions, whereas tensor parallelism splits features. The number of all-reduces is therefore the same for dense prefill, FLS, and \method{} (48 per prefill for LFM2.5-8B-A1B and 60 for LFM2-2.6B), and \method{} moves 7--9\% fewer all-reduce bytes than FLS.

\begin{table}[htbp]
\centering
\caption{\textbf{Two-GPU pipeline and tensor parallelism.} Speedups of \method{} over FLS. TTFT is the time to first token, and throughput uses the cost-balanced split. The last three columns give the all-reduce volume per prefill under tensor parallelism.}
\label{tab:further-parallel}
\begin{tabular}{@{}lrrrrrrr@{}}
\toprule
 & & \multicolumn{2}{c}{Pipeline} & \multicolumn{4}{c}{Tensor parallel} \\
\cmidrule(lr){3-4}\cmidrule(l){5-8}
 & & & & & \multicolumn{3}{c}{All-reduce MiB} \\
\cmidrule(l){6-8}
Model & Prompt tokens & TTFT & Throughput & Speedup & Dense & FLS & \method{} \\
\midrule
LFM2.5-8B-A1B & 8,192 & $1.080\times$ & $1.076\times$ & $1.073\times$ & 1,536 & 1,472 & 1,344 \\
 & 16,384 & $1.092\times$ & $1.086\times$ & $1.085\times$ & 3,072 & 2,944 & 2,688 \\
 & 32,768 & $1.105\times$ & $1.094\times$ & $1.096\times$ & 6,144 & 5,888 & 5,376 \\
\addlinespace
LFM2-2.6B & 8,192 & $1.069\times$ & $1.069\times$ & $1.068\times$ & 1,920 & 1,856 & 1,728 \\
 & 16,384 & $1.076\times$ & $1.065\times$ & $1.072\times$ & 3,840 & 3,712 & 3,456 \\
 & 32,768 & $1.081\times$ & $1.063\times$ & $1.077\times$ & 7,680 & 7,424 & 6,912 \\
\bottomrule
\end{tabular}
\end{table}

\subsection{Prefix Reuse}
\label[appendix]{app:further-prefix}

Prefix caching and \method{} are complementary. A cache hit removes the shared prefix for every schedule, and \method{} reduces the work on the uncached tokens. In \cref{tab:further-prefix}, a prefix of 8K or 32K tokens is prefilled densely and cached, and only a fresh suffix is prefilled. Because the continuation state of \method{} is complete, later turns reuse it unchanged (\cref{thm:exact}).

\begin{table}[htbp]
\centering
\caption{\textbf{Prefill of a fresh suffix after a cached prefix.} Speedup of \method{} over FLS on LFM2.5-8B-A1B.}
\label{tab:further-prefix}
\begin{tabular}{@{}lrrrr@{}}
\toprule
 & \multicolumn{4}{c}{Suffix tokens} \\
\cmidrule(l){2-5}
Cached prefix & 64 & 256 & 1,024 & 4,096 \\
\midrule
8K tokens & $1.030\times$ & $1.028\times$ & $1.040\times$ & $1.077\times$ \\
32K tokens & $1.027\times$ & $1.034\times$ & $1.068\times$ & $1.097\times$ \\
\bottomrule
\end{tabular}
\end{table}

\subsection{Planning Cost}
\label[appendix]{app:further-planner}

No graph is built at run time. The planner evaluates the row recurrence of \cref{eq:recurrence}, which for suffix supports is the closed form of \cref{eq:buffer}, in one backward pass over the layers. Its cost is therefore linear in depth and independent of prompt length. On the A100 host it takes 16.4\,$\mu$s for $L=32$ and stays within 16.2--16.8\,$\mu$s for prompts from 128 to 1,048,576 tokens. It grows from 2.3\,$\mu$s at $L=4$ to 107\,$\mu$s at $L=256$. For Mistral-7B at 16K tokens, planning is about 0.001\% of the prefill time, and every timing in this paper includes it (\cref{app:statistics}).

\subsection{Numerical Behavior in BF16}
\label[appendix]{app:further-numerics}

\cref{thm:exact} holds in real arithmetic. This subsection compares the BF16 outputs of \method{} with those of dense prefill.

\paragraph{Natural text.}
On BF16 Mistral-7B with FA2, 100 held-out books, and four prompt lengths, the mean difference in negative log-likelihood between \method{} and dense prefill is at most $7.1\times10^{-6}$ nats per token in magnitude, with every 95\% interval inside $\pm2\times10^{-5}$. There is no argmax disagreement in 102,400 teacher-forced steps or in 204,800 continuation steps, and 256-token greedy generations equal those of dense prefill in 100 of 100 cases at 16K tokens and at 32,512.

\paragraph{Comparison with ordinary dense executions.}
On LFM2-2.6B, LFM2.5-8B-A1B, Laguna-XS.2, and Gemma-3-4B, with five books at 8K and 32K tokens, we compare \method{} with two ordinary dense executions: chunked prefill with 2,048-token chunks, and one-shot dense prefill with a different attention kernel. In all 40 runs, the largest logit deviation of \method{} from one-shot dense prefill is no larger than that of either.

\paragraph{Long-context retrieval.}
In a needle-in-a-haystack test, a sentence that states a seven-digit number is inserted at ten depths of each of two books, and the model is asked for the number. Over 120 prompts (Gemma-3-4B at 8K, 32K, and 128K tokens, and LFM2.5-8B-A1B at 8K, 32K, and 124K), \method{} answers exactly the same prompts correctly as dense prefill.
\endgroup

\end{document}